\documentclass{article}

\usepackage{arxiv}

\usepackage[utf8]{inputenc} 
\usepackage[T1]{fontenc}    

\usepackage{url}         

\usepackage[hidelinks]{hyperref}

\usepackage{booktabs}       
\usepackage{amsfonts}       
\usepackage{nicefrac}       
\usepackage{microtype}      
\usepackage{lipsum}		
\usepackage{graphicx}
\usepackage{natbib}
\usepackage{doi}
\usepackage{xcolor}         
\usepackage{multirow}

\usepackage{amsmath}
\usepackage{subcaption} 
\usepackage[table]{xcolor}
\usepackage{comment}
\usepackage{subcaption}
\usepackage[normalem]{ulem}
\usepackage{enumitem}
\usepackage{fontawesome5}
\usepackage{xcolor}

\definecolor{citationblue}{HTML}{2456A6}

\hypersetup{
    colorlinks=true,
    citecolor=citationblue,
    linkcolor=black,
    urlcolor=black
}

\definecolor{authorpurple}{HTML}{4621A8}
\definecolor{labpink}{HTML}{C51875}

\newcommand{\mydata}{\texttt{SumReason}}
\title{\mydata{}: A Benchmark for Reasoning-Driven Query-Conditioned and Standard Video Summarization}

\author{%
  \parbox{1.0\textwidth}{%
    \centering \fontsize{12}{15}\selectfont\bfseries
    {
\href{https://scholar.google.com/citations?user=bXRqro0AAAAJ&hl=en&oi=ao}{%
    \textcolor{authorpurple}{Mario Barbara}%
}\thanks{Corresponding author.}\color{authorpurple}, \quad
    Amir Mallak, \quad Giries Abu Ayoub, \quad Amit Kuperminz,      \\    Dana Bsharat-Maalouf,  \quad Alaa Khamis,  \quad Joelle Abu-Hani,  \quad
    Waseem Mousa,  \\ Rami Simaan,  \quad Ariel Feldman,  \quad \color{black} and \quad \href{https://scholar.google.com/citations?user=bXRqro0AAAAJ&hl=en&oi=ao}{%
    \textcolor{authorpurple}{Alaa Maalouf}}
    }\\[0.5cm]
{
\href{https://cis.haifa.ac.il/staff/alaa-maalouf/}{\color{labpink}GOATS Lab}\color{labpink}, Department of Computer Science, University of Haifa
}
  }\\[1.2cm]
    {Corresponding author: {\href{mailto:mar.barbara98@gmail.com}{\color{blue}\texttt{mar.barbara98@gmail.com}}}}\\
{\color{black}\faGlobe}\hspace{2mm}
\href{https://github.com/mario998-hash/SumReason}{
    \textcolor{blue!70!black}{
        \underline{\texttt{Github/SumReason}}
    }
}
}

\date{}

\begin{document}
\maketitle

\begin{abstract}
Video summarization benchmarks have largely evolved along two disconnected tracks: standard summarization datasets that assume a single notion of importance, and query/text-conditioned datasets whose queries often reduce to simple object or concept retrieval/matching. As a result, current benchmarks do not adequately test whether models can adapt summaries to user intent or perform the temporal, semantic, and knowledge-based reasoning required in realistic settings. We introduce \mydata{}, a unified benchmark for both standard and query-conditioned video summarization that explicitly targets this gap of reasoning-intensive video understanding. The dataset contains 37 videos, 60 video-query pairs, and 25 query-independent annotation sets, with 850 total annotations from 10 annotators. Its query hierarchy spans Direct Visual, Temporal Reasoning, High-Level Semantic Understanding, and External Knowledge Reasoning, and is designed to shift focus toward both salient and secondary events. ~\mydata{} combines strong annotation reliability with increased task difficulty: it achieves higher inter-annotator agreement than legacy benchmarks in the standard setting, while query-conditioned summaries overlap with standard summaries by only 30--40\% on average, confirming substantial query-induced semantic shifts. Across extensive evaluations of $>15$ video summarization methods and frontier open- and closed-source MLLMs, current systems exhibit substantial limitations on ~\mydata{}: standard summarization methods show markedly smaller gains than on established datasets, while MLLMs reveal a persistent reasoning gap in the query-conditioned setting. We position ~\mydata{} as a benchmark for studying intent-aware summarization moving beyond surface-level visual matching.
\end{abstract}

\begin{figure}[t]
    \centering
    \includegraphics[width=1.0\linewidth]{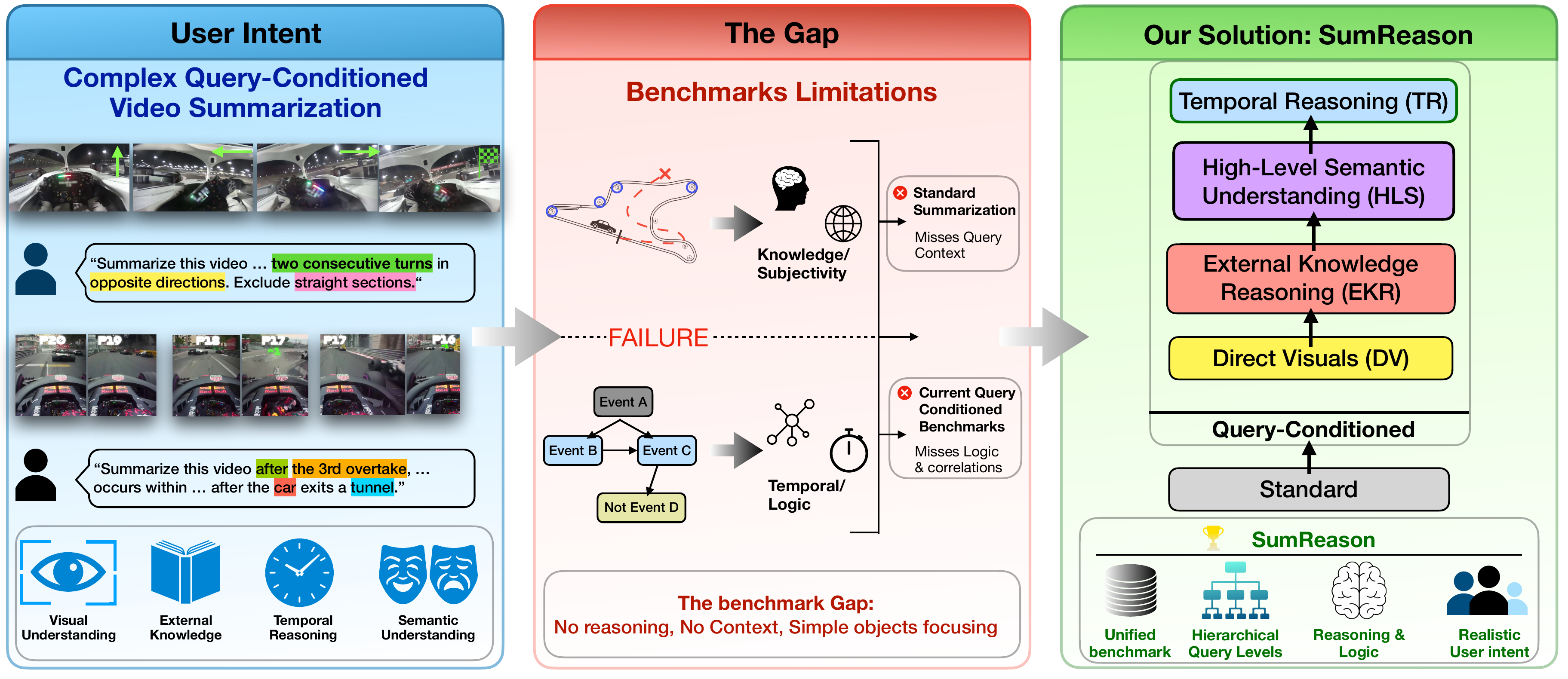}
    \caption{\textbf{~\mydata{} benchmark.} While standard video summarization is query-agnostic and current query-conditioned models are restricted to simple object retrieval, ~\mydata{} introduces a hierarchical benchmark. Our framework evaluates a model’s capacity for complex reasoning, including temporal dependencies, external knowledge, and high-level semantic intent.}
    \label{fig:main_figure}
\end{figure}
\section{Introduction}\label{sec:introduction}

The massive proliferation of video content has fundamentally strained traditional methods of digital media storage, processing, and consumption~\citep{ma2002user,money2008video,truong2007video}. Powered by the ubiquity of mobile hardware and the boom of social media, video data is now produced at a staggering volume~\citep{apostolidis2021video}. This explosion has resulted in chronic information overload, where identifying valuable insights within vast quantities of raw, unstructured footage becomes a significant hurdle.

\noindent\textbf{Video summarization.} In response to these difficulties, \emph{video summarization} has become a cornerstone of computer vision research~\citep{rochan2018video,zhang2016video}. The goal of this task is to distill lengthy videos into brief, high-fidelity representations that retain the core narrative. By filtering for the most salient segments, summarization enables viewers to efficiently understand a video's substance without the need for full-length playback~\citep{hussain2021comprehensive,otani2017video}. This process not only streamlines storage and bandwidth usage~\citep{almeida2012vison,muhammad2019deepres} but also empowers diverse applications, ranging from forensic investigation and surveillance monitoring~\citep{antani2002survey,zhang2016context} to the curation of educational resources and sports highlights~\citep{mahapatra2018videoken,alrumiah2022educational}.

\noindent\textbf{Limitations of existing datasets.} Despite the proliferation of video data, existing benchmarks suffer from four critical bottlenecks that hinder the development of human-centric summarization systems.

\textbf{The assumption of static importance.} First, there is a general lack of query/text-conditioned benchmarks. The majority of established datasets~\citep{gygli2014creating, song2015tvsum,de2011vsumm,chu2015video,zeng2016title} are designed for generic summarization, which assumes that a video has a single, static set of important segments. This ignores the reality that "importance" is a function of user intent; without query-based frameworks, models cannot learn to adapt their output to specific information needs.

\textbf{Retrieval vs. reasoning benchmarks.} Second, among the few available query-focused datasets, there is a distinct lack of diversity in query hardness. Existing benchmarks~\citep{sharghi2016query} typically rely on simple, explicit visual cues (e.g., "Focus on \emph{CAR/SKY/TREE}"), which we categorize as \emph{low-level retrieval} rather than true summarization. VidSum-Reason~\citep{barbara2025prompts} introduced four categories of reasoning-oriented queries as a proof of concept for using a language model to judge fine-grained video relevance. The dataset provided an initial testbed for modern MLLMs. Evaluating those models on the dataset and examining the effect of providing full-video context as input remained open. Its scoring protocol assigned general narrative importance to shots unrelated to the query, so reference summaries could include shots that contributed to the story without answering the query. ~\mydata{} evaluates standard and query-conditioned summarization on shared videos, with separate human annotations for general importance and query relevance and broader coverage of complex reasoning queries. They~\citep{vasudevan2017query,huang2020query} lack a graded spectrum of "hardness" that challenges a model’s ability to perform long-term temporal reasoning, such as identifying cross-scene correlations where the importance of a segment depends on events occurring minutes apart. Furthermore, they provide little room for high-level semantic comprehension or causal understanding, where the model must infer why an event is significant based on the narrative flow rather than just what is appearing on screen. Without such diversity, current benchmarks cannot distinguish between a model that simply matches keywords to pixels and one that understands the underlying video logic.

\textbf{Task mismatch in modern benchmarks.} Third, recent multimodal video datasets~\citep{grauman2022ego4d} as well as narrative-oriented resources~\citep{caba2015activitynet} provide rich language annotations for long-form video understanding, yet they are fundamentally not designed for video summarization. Formulated primarily for long-form understanding, they lack explicit summary targets, standardized evaluation protocols, and supervision for selecting compact video subsets. Consequently, they serve as auxiliary training sources for representation learning~\citep{bain2021frozen,miech2019howto100m} rather than as benchmarks to evaluate summarization quality, particularly in reasoning-heavy and query-conditioned settings, specifically for evaluating current multimodal LLMs~\citep{zhu2025internvl3,yang2025qwen3,openai2026gpt56,google2026gemini31pro}.

\textbf{Multi-perspective absence.} Finally, many of the current benchmarks~\citep{fu2017video,potapov2014category,sharghi2016query} are limited by single-annotation ground truths. This "single notion of importance" prevents the dataset from capturing multiple, equally valid interpretations that different users might have for the same video and query. 
\uline{Consequently, there is an urgent need for a unified benchmark that supports multi-perspective, standard, and query-driven summarization across multiple levels of difficulty—from basic visual elements to complex temporal dependencies and correlations—to serve as a testbed for the video summarization methods.} 

\textbf{One dataset to rule them all.} To address these limitations, we introduce ~\mydata{}, a unified benchmark designed to catalyze the next generation of video summarization models. By constructing a sophisticated query hierarchy that transcends simple object retrieval, our benchmark bridges the divide between query-independent and query-conditioned summarization. Unlike existing datasets that treat these as isolated challenges, ~\mydata{} provides a holistic framework where importance and relevance are evaluated simultaneously within identical video contexts. To capture the inherent subjectivity of human perception, we provide multiple independent annotations per query, moving beyond the restrictive single-consensus paradigm. Furthermore, our queries are explicitly structured according to a hardness hierarchy—specifically targeting long-term temporal reasoning, cross-scene correlation, and causal understanding—as illustrated in Figure~\ref{fig:main_figure}.

\textbf{Our primary contributions are summarized as follows:}\par

\noindent \textbf{(i) A unified summarization benchmark.} We propose the first dataset that provides a common ground for evaluating both query-independent and query-conditioned summarization, allowing for a comparative analysis of "general importance" versus "specific relevance." \textbf{(ii) Reasoning-driven query hierarchy.} We introduce a diverse set of text queries categorized by hardness levels, moving beyond simple object retrieval to include complex tasks requiring high-level semantic comprehension, temporal dependencies, and external knowledge. \textbf{(iii) Multi-annotator ground truths.} To reflect the subjective nature of the task, we provide multiple, non-aggregated ground truths per video and video/query pair, enabling a more robust evaluation of model diversity and alignment with varied human interpretations. \textbf{(iv) Comprehensive experimental evaluation.} We provide an extensive benchmark of over 15 state-of-the-art video summarization methods and state-of-the-art MultiModal-LLMs. Our results demonstrate that modern models have a significantly harder time improving upon the random baseline when compared to legacy benchmarks, confirming that our dataset successfully surpasses the performance ceiling reached by previous data and identifying key challenges for future development.


\section{Related Work}
\textbf{Query-independent video summarization benchmarks.} Two datasets currently dominate the standard video summarization landscape: SumMe~\citep{gygli2014creating} and TVSum~\citep{song2015tvsum}. \textit{SumMe} provides multiple user-generated summaries as key-shots, typically constrained to 5--15\% of the video length. \textit{TVSum} offers shot- and frame-level importance scores on a 1--5 scale, collected from multiple annotators. Other datasets, such as \textit{OVP} and \textit{YouTube}~\citep{de2011vsumm}, utilize sets of key-frames for evaluation. 
Subsequent efforts, including CoSum~\citep{chu2015video}, MED-Summaries~\citep{potapov2014category}, VTW~\citep{zeng2016title}, and FPVSum~\citep{ho2018summarizing}, expanded content diversity and annotation formats. However, these benchmarks share a fundamental limitation: they assume a \emph{single, static notion of importance} per video, ignoring the inherent subjectivity of relevance driven by user intent. Consequently, standard video summarization remains anchored to legacy datasets like TVSum and SumMe, while recent extensions are often restricted by domain-specific scopes~\citep{kontostathis2024human} or reliance on proxy annotations~\citep{caba2015activitynet}.

\textbf{Query-conditioned video summarization benchmarks.} 
To address the lack of flexibility in standard benchmarks, 
QFVS~\citep{sharghi2017query} was the first to introduce textual queries by annotating 5-second shots with semantic labels. However, its formulation often reduces summarization to a binary highlight detection task based on simple visual entities (e.g., \textit{car}, \textit{tree}). RAD~\citep{vasudevan2017query} and RAD-Based~\citep{huang2020query} extended this with graded relevance scores, yet queries remained generic and concept-driven (e.g., \textit{Audi, Barbie Girl}). Crucially, such datasets mostly reduce the task to matching basic visual entities, overlooking the semantic and narrative structure that determines importance in holistic summarization, as well as temporal, reasoning-based, and context-dependent relevance.
VidSum-Reason~\citep{barbara2025prompts} contains 20 video--query pairs across nine videos. Its four categories range from simple object and attribute matching to reasoning-oriented requests, with limited coverage of complex queries. ~\mydata{} provides higher coverage of videos and queries and includes more complex requests such as tracking event order, counting repeated events, and reasoning across scenes.

\textbf{Modern landscape.} Large-scale multimodal datasets such as Ego4D~\citep{grauman2022ego4d} and ActivityNet~\citep{caba2015activitynet} Captions have advanced temporal grounding and captioning through dense natural language supervision. Similarly, SynopGround~\citep{tan2024synopground} introduces narrative-level alignment to capture higher-level semantics. However, these benchmarks are not designed for video summarization, lacking keyshot-based summaries, standardized evaluation protocols, and direct supervision for content selection. Large-scale benchmarks with explicit segment or summary annotations also target different tasks, including script-driven summarization (S-VideoXum)~\citep{mylonas2025sd}, moment retrieval and highlight detection (QVHighlights)~\citep{lei2021detecting}, cross-modal summarization (VideoXum)~\citep{lin2023videoxum}, and query-independent summarization using replay-derived importance labels (Mr.\ HiSum)~\citep{sul2023mr}. These protocols leave open how well models assemble a duration-constrained summary in response to a query requiring temporal reasoning or external knowledge.

\textbf{Video summarization methods.}
Standard methods identify representative segments under a query-independent prior. Supervised approaches span LSTM-based models~\citep{zhang2016video,zhou2017reinforcevsumm}, encoder-decoders~\citep{mahasseni2017unsupervised}, attention-based architectures~\citep{fajtl2018summarizing,hsu2023video}, and CNN-based methods~\citep{rochan2018video,zhu2020dsnet,son2024csta}. Unsupervised methods exploit diversity and representativeness through reinforcement learning~\citep{apostolidis2020ac}, temporal segmentation~\citep{10904447}, and restorative scoring~\citep{mehryar2023icip,xin2025mpa,chen2022video}. More recently, zero-shot approaches using LLMs and video-language models (VidLMs) have emerged~\citep{barbara2025prompts,saito2025narrativity,hua2025v2xum,lee2025video}. However, most remain \emph{intent-agnostic}. Although language-guided frameworks have been explored~\citep{barbara2025prompts,narasimhan2021clip}, limited reasoning-oriented datasets have largely restricted evaluation to simpler concept-matching tasks. Additional in-depth comparisons with legacy and large-scale benchmarks are provided in Appendix~\ref{sec:app_comp}.

\section{\mydata{} Dataset}\label{sec:dataset}

\textbf{Dataset overview.} In this section, we introduce ~\mydata{}, a unified benchmark designed for both standard video summarization and the relatively underexplored task of query-conditioned video summarization: It consists of 37 videos, with an average duration of approximately 4 minutes, covering a diverse set of categories, including sports, vlogs, how-to, CGI, and first-person videos. Each video is paired with 1–3 user queries, resulting in a total of 60 video-query pairs. Of the 37 videos, 25 are additionally annotated for standard (query-independent) video summarization. 
Unlike existing datasets, ~\mydata{} design makes the benchmark substantially more challenging and better aligned with real-world, user-driven information needs, where relevance is conditioned on specific intents and targets scenarios where queries often refer to \emph{secondary or non-salient events} rather than to the dominant moments.

\subsection{Data Collection}

\textbf{Videos.} Videos were collected from YouTube and the YouTube-8M~\citep{abu2016youtube} dataset. We ensured that each selected video satisfied the following criteria: 
(i) Publicly available for research use, 
(ii) Duration between 1 and 10 minutes, 
(iii) Contains a clear core message, theme, or main sequence of events, and 
(iv) Includes well-defined important events with minimal ambiguity in their relative importance.

\textbf{Queries.} Queries were constructed based on one or more of the following aspects:
(i) \textbf{Visual Content}: focuses on explicit actions or entities (e.g., \textit{"Focus on scenes where the score changes"}, for a basketball highlight video that includes the final minutes of the game);
(ii) \textbf{Underlying Message}: requires reasoning about the emotional arc or narrative progression (e.g., \textit{"Highlight scenes that show a clear emotional shift"}, for a video of a one-legged boy being gifted a one-legged puppy, where the boy jumps through a range of different emotions—from initial rejection and frustration to a moment of realization and final bonding); and (iii) \textbf{Overall Theme}: based on the unique atmosphere of the footage (e.g., \textit{"Focus on scenes that demonstrate the out-of-the-ordinary dining experience"}, for a video of a theatrical, high-energy meal where chefs perform showmanship—like fire flares and spatula tricks—cooking directly in front of the customer). For more query examples see Appendix~\ref{sec:app_more_query_exp}.

Queries were iteratively refined to ensure precision, reduce ambiguity, and align each query with specific target events. For example, \textit{"Focus on Halal-friendly recipes containing the most visible vegetables"} was revised to \textit{"Focus on Halal-friendly recipes containing at least two types of vegetables"} to remove the subjective notion of ``most visible.'' Queries were also designed hierarchically to capture both salient and secondary events, spanning visual, temporal, spatial, semantic, and knowledge-based reasoning.

\subsection{Annotation Protocol}

Because video summarization is inherently subjective, a single unambiguous ground truth is difficult to define. Following established datasets~\citep{gygli2014creating,song2015tvsum}, we therefore rely on human importance scores assigned to temporal segments rather than predefined summaries. This fine-grained annotation supports multiple valid summaries and flexible benchmarking.

\begin{table}[t]
\centering
\caption{\textbf{Descriptive analysis and annotation consistency across reasoning domains.} We report the scale of each category and the consensus reached during the majority-vote classification of queries (Cat.Agr.). Inter-annotator consistency is evaluated using summary-level metrics ($\kappa$, $\alpha$, $F_1$) and frame-level correlations ($\rho$, $\tau$), both reported as mean $\pm$ standard deviation.}
\label{tab:category_analysis}
\resizebox{1.0\textwidth}{!}{%
\begin{tabular}{l|ccc|ccc|cc}
\toprule
\multirow{2}{*}{\textbf{Cat.}} 
& \multicolumn{3}{c|}{\textbf{Descriptive Analysis}} 
& \multicolumn{3}{c|}{\textbf{Summary Consistency}} 
& \multicolumn{2}{c}{\textbf{Frame Score Consistency}} \\
\cmidrule(lr){2-4} \cmidrule(lr){5-7} \cmidrule(lr){8-9}
& \textbf{\#Qry} 
& \textbf{\#Vid} 
& \textbf{Cat.Agr. (\%)} 
& \textbf{Fleiss' $\kappa$} $\uparrow$ 
& \textbf{Cron. $\alpha$ (\%)} $\uparrow$ 
& $\mathbf{\overline{Pair.F_1}}$ $\uparrow$ 
& \textbf{Spear. $\rho$} $\uparrow$ 
& \textbf{Kend. $\tau$} $\uparrow$ \\
\midrule
DV  
& 18 & 15 & 88.30 
& $0.57 \pm 0.17$ 
& $92.0 \pm 4.7$ 
& $0.63 \pm 0.15$ 
& $0.608 \pm 0.184$ 
& $0.579 \pm 0.181$ \\

TR  
& 20 & 18 & 86.50 
& $0.58 \pm 0.17$ 
& $92.3 \pm 4.0$ 
& $0.64 \pm 0.15$ 
& $0.578 \pm 0.196$ 
& $0.539 \pm 0.191$ \\

HLS 
& 9 & 7 & 83.30 
& $0.59 \pm 0.14$ 
& $93.0 \pm 4.7$ 
& $0.65 \pm 0.12$ 
& $0.594 \pm 0.161$ 
& $0.556 \pm 0.159$ \\

EKR 
& 13 & 9 & 76.15 
& $0.59 \pm 0.15$ 
& $93.0 \pm 4.0$ 
& $0.65 \pm 0.13$ 
& $0.570 \pm 0.138$ 
& $0.537 \pm 0.134$ \\
\midrule
\textbf{Overall} 
& \textbf{60} 
& \textbf{37} 
& \textbf{83.56} 
& $\mathbf{0.58 \pm 0.16}$ 
& $\mathbf{92.5 \pm 4.2}$ 
& $\mathbf{0.64 \pm 0.14}$ 
& $\mathbf{0.588 \pm 0.173}$ 
& $\mathbf{0.553 \pm 0.169}$ \\
\bottomrule
\end{tabular}
}
\end{table}

\textbf{Task setup.}
As a result we've collected a total of 850 annotations from 10 annotators, including 600 query-conditioned annotations and 250  standard (query-independent) annotations, i.e., 60 and 25 for each of the 10 annotators. 
During the annotation process, annotators were instructed to follow these steps:
(i) Carefully read the query and ensure full understanding. For example, for the query: "Focus on Halal-friendly recipes containing at least two types of vegetables," annotators must correctly interpret both dietary constraints (e.g., pork is not Halal) and ingredient categories (e.g., garlic is considered a vegetable).
(ii) Watch the entire video from start to end (without audio).
(iii) Following the protocol established in ~\citet{song2015tvsum}, videos were partitioned into 2-second fixed-length shots. This granularity provides a balanced trade-off between local temporal context and the maintenance of visual coherence.
(iv) Assign an importance score ranging from 1 (not important) to 5 (very important) to each shot, based on its relevance to the query.
(v) Annotators were explicitly instructed \textbf{not to treat the task as binary highlight detection}, but instead to assign scores that reflect the \emph{relative importance of each shot within the full video context}.
(vi) Contextual importance was emphasized: shots surrounding key events may receive non-zero scores if they contribute to the buildup or interpretation of important moments.

\textbf{Query categories.}
In addition to assigning shot-level importance scores, annotators were asked to categorize each query into a predefined semantic category. 
These categories allow us to systematically analyze how different reasoning requirements affect both annotation consistency and model performance. \textbf{The query categories are defined as follows:}\par

\noindent \textbf{(i) Direct visual (DV).} Queries that can be answered by observing objects, actions, attributes, or events within short video segments, without requiring temporal reasoning or external knowledge. \textbf{(ii) Temporal reasoning (TR).} Queries that require understanding event order, duration, repetition, or long-range temporal dependencies across the video. \textbf{(iii) High-level semantic understanding (HLS).} Queries that rely on abstract interpretation, such as emotions, intent, narrative importance, social context. \textbf{(iv) External knowledge reasoning (EKR).} Queries that require knowledge beyond what is explicitly shown in the video, including cultural, technical, ethical, or domain-specific understanding.

\textbf{Annotation protocol.} \textbf{(i) Standard importance scoring.} In the query-independent setting, annotators assigned each shot an importance score from 1--5 based on its relevance to the video's main theme, message, and primary events, without conditioning on an external query. \textbf{(ii) Score-distribution regularization.} To support concise summary generation, annotators were encouraged to maintain a skewed score distribution in which only a small subset of shots received high importance. Specifically, scores of 4--5 were assigned to no more than 20\% of the segments, while most segments received lower scores, following prior annotation protocols~\citet{song2015tvsum,vasudevan2017query,huang2020query}. \textbf{(iii) Validation.} All annotations were manually reviewed by three evaluators. Annotations that violated the predefined guidelines, including insufficient score regularization or inconsistent temporal scoring, were rejected and re-annotated until they satisfied the acceptance criteria. We also assessed agreement between the annotation-derived summaries
and summaries independently selected by three blinded human validators. Further details on the annotation and validation procedures are provided in Appendix~\ref{sec:app_Additional Annotation Details}.

\definecolor{highlight}{HTML}{D5E8D4} 
\begin{table}[t]
\centering
\caption{\textbf{Comparative analysis of annotation consistency on standard summarization benchmarks.} We evaluate ~\mydata{} against SumMe and TVSum using summary-level ($\kappa$, $\alpha$, $F_1$, PoH, PoR) and frame-level ($\rho$, $\tau$) metrics. Our dataset demonstrates superior inter-annotator agreement and internal consistency across all indicators.}
\label{tab:standard_analysis}
\resizebox{0.9\textwidth}{!}{%
\begin{tabular}{l|ccccc|cc}
\toprule
\multirow{2}{*}{\textbf{Dataset}} & \multicolumn{5}{c|}{\textbf{Summary Consistency}} & \multicolumn{2}{c}{\textbf{Frame Score Consistency}} \\
\cmidrule(lr){2-6} \cmidrule(lr){7-8}  
& \textbf{Fleiss' $\kappa$} $\uparrow$ & \textbf{Cron. $\alpha$\;(\%)} $\uparrow$ & $\mathbf{\overline{Pair.F_1}}$ $\uparrow$ & \textbf{PoH} $\uparrow$ & \textbf{PoR} $\downarrow$ & \textbf{Spear. $\rho$} $\uparrow$ & \textbf{Kend. $\tau$} $\uparrow$ \\ \midrule
SumMe & 0.210 & 74 & 0.31 & 55.30 & 44.90 & 0.213 & 0.205 \\
TVSum & 0.458 & 81 & 0.538 & 54.80 & 58.60 & 0.204 & 0.177 \\
\rowcolor{highlight} \textbf{Ours} & 0.540 & \textbf{92} & 0.610 & \textbf{61.53} & \textbf{54.50} & 0.394 & 0.348 \\ \bottomrule
\end{tabular}
}
\end{table}


\section{Experimental Study}\label{sec:experiments}

\textbf{Frame-, shot-, and fragment-level scores.} Annotations are first collected at the shot level, using fixed 2-second shots. Each frame then inherits the score assigned to its corresponding shot. Finally, frame-level scores are aggregated into the dataset-specific predefined fragments used for summary construction. Given a fixed summary-length budget, the final summary is obtained by selecting the set of fragments that maximizes the total fragment importance score using a Knapsack algorithm. Additional details are provided in Section~\ref{sec:benchmarking} and in Section~\ref{sec:app_eval_setup} of the Appendix.

\subsection{Inter-Annotator Agreement.}
To assess the quality of the \mydata{} annotations, Table~\ref{tab:category_analysis} reports both dataset composition and inter-annotator consistency. At the summary level, Fleiss' $\kappa$ measures agreement beyond chance, Cronbach's $\alpha$ measures internal consistency, and mean pairwise $F_1$ quantifies overlap between annotators' selected summaries, following prior work~\citet{gygli2014creating,song2015tvsum,apostolidis2020performance}. At the frame level, Spearman's $\rho$ and Kendall's $\tau$ measure rank correlation between annotators' importance scores. 

\textbf{Query-conditioned agreement.}
Across reasoning categories, Cat.Agr. ranges from $88.30\%$ for Direct Visual (DV) to $76.15\%$ for External Knowledge Reasoning (EKR). Summary-level consistency remains stable, with overall Fleiss' $\kappa=0.58$, Cronbach's $\alpha=92.5\%$, and mean pairwise $F_1=0.64$. Frame-level scores also show consistent positive agreement, with overall Spearman's $\rho=0.588$ and Kendall's $\tau=0.553$. Together, these results indicate that annotators maintain broadly consistent summary selections and frame-level rankings across the categories.

\begin{figure}[h]
    \centering
    \includegraphics[width=1.0\linewidth]{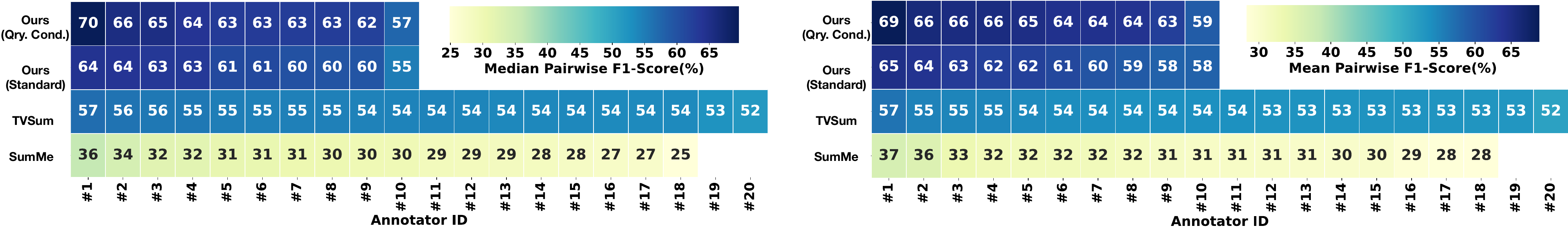}
    \caption{\textbf{Inter-annotator agreement (mean and median pairwise F1-score).} 
    Each cell represents the agreement of a single annotator with all other annotators within the same dataset, measured as F1-score(\%), rounded to the nearest integer. 
    Left: median pairwise F1-score. Right: mean pairwise F1-score. Notably, the lowest-performing annotator in our dataset still achieves higher agreement than annotators from other datasets.}
    \label{fig:mean_inter_annotatorf1}
\end{figure}

\textbf{Inter-annotator agreement for query-independent summaries.}
Table~\ref{tab:standard_analysis} compares \mydata{} with established benchmarks using summary- and frame-level agreement metrics. Mean pairwise $F_1$ measures summary overlap, while Spearman's $\rho$ and Kendall's $\tau$ measure frame-level rank agreement. We also report \textbf{PoR}, a random baseline obtained by sampling frame-importance scores from a Gaussian prior, and \textbf{PoH}, a leave-one-out human ceiling averaged over 100 runs. ~\mydata{} achieves Fleiss' $\kappa=0.54$ and Cronbach's $\alpha=92$, exceeding SumMe ($0.21/74$) and TVSum ($0.45/81$). PoH reaches $61.53\%$, while frame-level agreement reaches $\rho=0.394$ and $\tau=0.348$, with Spearman's $\rho$ nearly twice that of TVSum. The lower PoR ($54.5\%$ vs.\ $58.6\%$ for TVSum) further indicates a more discriminative evaluation setting. We restrict this comparison to datasets with multiple independent annotations~\citep{chu2015video,fu2017video,zeng2016title}.

\textbf{Visualization of inter-annotator agreement.} As shown in Figure~\ref{fig:mean_inter_annotatorf1}, the inter-annotator agreement trends demonstrate that the proposed dataset provides a clearer ground-truth anchor compared to legacy benchmarks, successfully surpassing the performance ceiling reached by current datasets. By calculating the mean F1-score of each individual annotator against the remaining pool, both the \textbf{Query-Conditioned} and \textbf{Standard} versions of our dataset achieve superior mean and median stability. Notably, our least agreed-with annotator maintains a higher agreement score of  $\approx$58\% —surpassing even the most agreed-with annotators in legacy datasets like \textbf{TVSum} ($\approx
$56\%) and \textbf{SumMe} ($\approx
$36\%). For the full pair-wise F1-score analysis for all the datasets, see Figure~\ref{fig:f1_heatmap_grid} in Appendix Section~\ref{sec:app_analysis}.

\subsection{Query-Induced Shift}\label{sec:Query-Induced Shift}
We measure how user queries alter video summaries both qualitatively and quantitatively.

\begin{figure}[t]
    \centering
\includegraphics[width=1.0\linewidth]{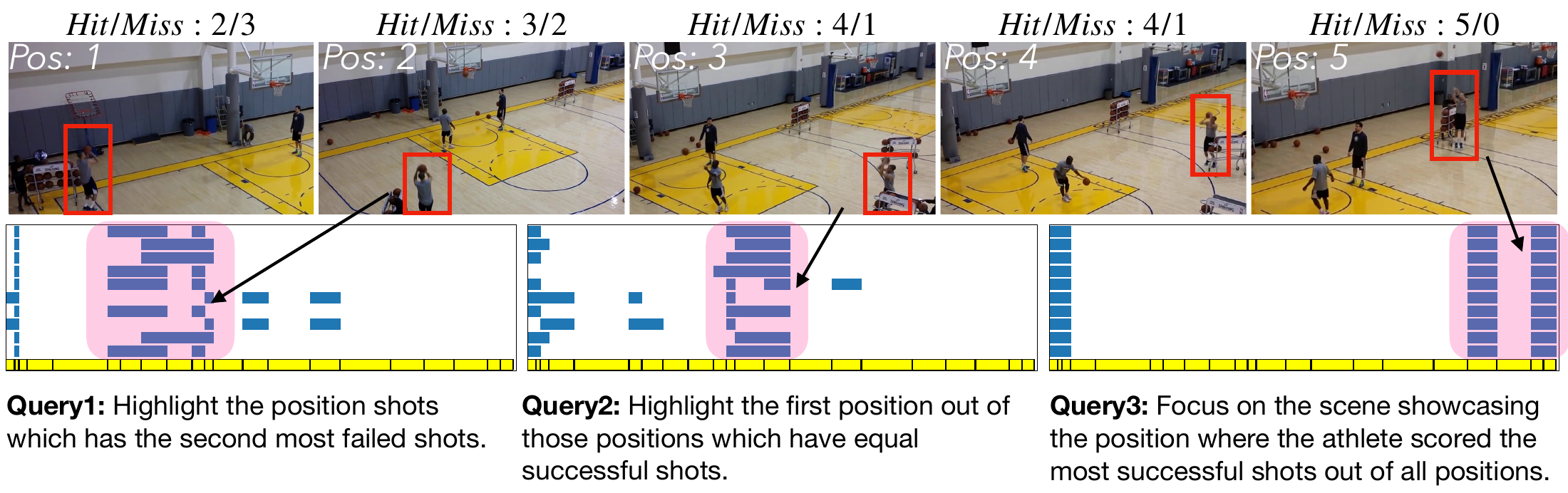}
    \caption{\textbf{Visualization of query-induced summary shift}. The yellow baseline represents the underlying temporal fragments of the source video. Each subsequent row displays the summary generated by an individual annotator (blue segments). The strong vertical alignment across rows confirms high inter-annotator consensus for each specific task. Conversely, the horizontal variation between queries, such as "\textbf{position with the second most failed attempts}" (Query 1) versus "\textbf{position with the most successful shots}" (Query 3), demonstrates a distinct shift in semantic focus.}
    \label{fig:summary_qualitative}
\end{figure}

\textbf{Qualitative example.} Figure~\ref{fig:summary_qualitative} shows that the same video yields distinct summaries under different queries. In the basketball example, the standard summary emphasizes successful shots, while query-conditioned summaries shift attention toward failed attempts, shot counts, and order- or location-dependent events. The vertical alignment across annotators (blue fragments) further indicates consistent query-driven changes in focus.

\begin{figure}[t]
     \centering
     \hspace{-0.1cm}
     \begin{subfigure}{0.53\linewidth}
        \centering
        \includegraphics[width=1.1\linewidth]{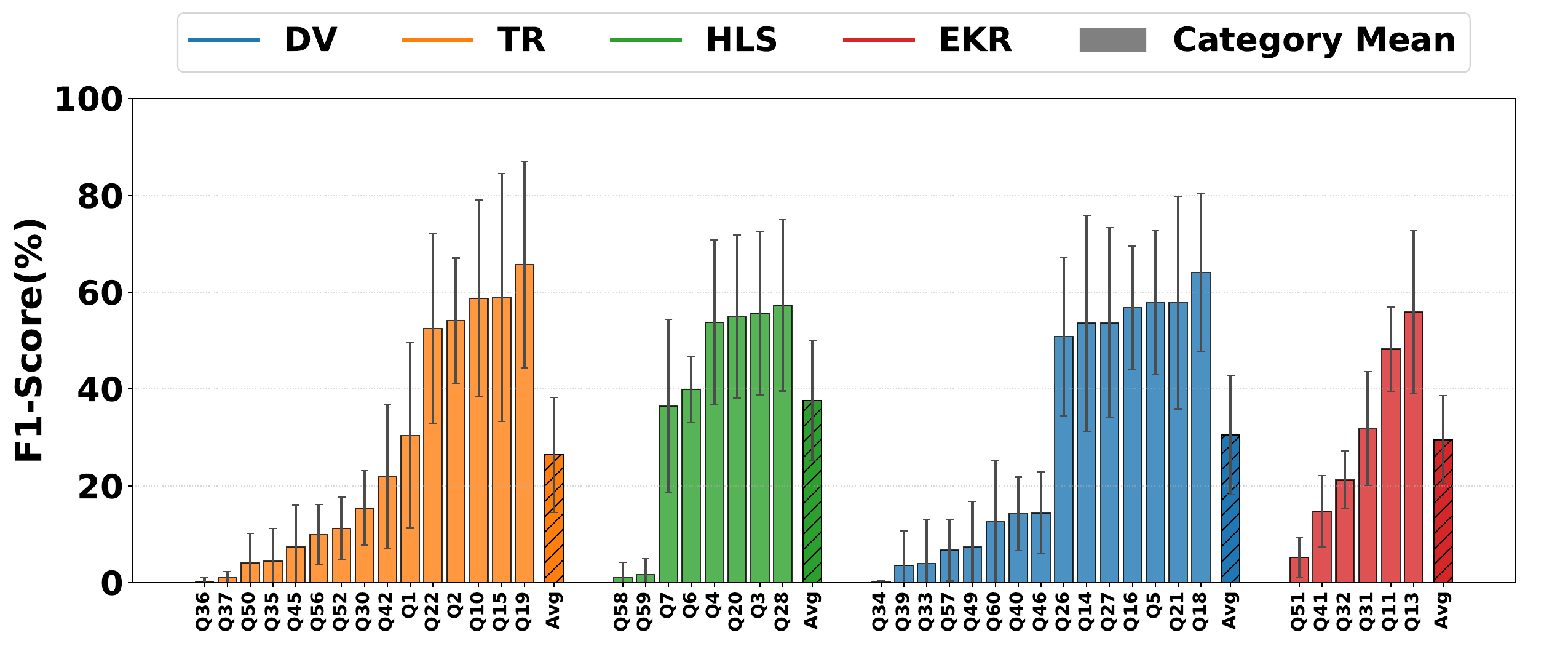}
        \caption{Impact of query conditioning}
        \label{fig:query_shift}
    \end{subfigure}
    \hfill 
     \begin{subfigure}{0.43\linewidth}
         \centering
         \includegraphics[width=0.95\linewidth]{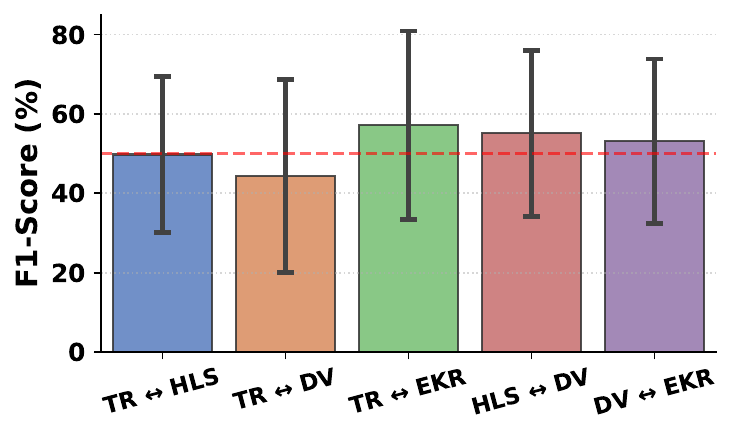}
         \caption{Inter-category semantic shift}
         \label{fig:category_shift}
     \end{subfigure}
     
     \caption{\textbf{Quantitative analysis of query-induced summary variance.} (a) We quantify the query-induced shift by computing the $F_1$-score between query-conditioned and standard summaries for each annotator; lower scores indicate a larger deviation from the standard summary. (b) We measure the variation between distinct query types by computing the $F_1$-score between different query-conditioned summaries for the same video, showing an average semantic shift of 50\%.}
     \label{fig:summary_shift_analysis}
\end{figure}

\textbf{Quantitative analysis.} For each video--query pair, we compute the $F_1$ overlap between query-conditioned and standard summaries across annotators. Figure~\ref{fig:query_shift} shows only 30--40\% average overlap, with TR and EKR often approaching zero, indicating that queries substantially redefine relevant content rather than merely refine global saliency. Figure~\ref{fig:category_shift} further shows that summaries of the same video differ by roughly 50\% across query categories. Additional fragment-level analysis is provided in Appendix~\ref{sec:app_frag_std}.



\subsection{Benchmarking Existing Video Summarization Methods}\label{sec:benchmarking}
\textbf{Evaluation setup.} To ensure a fair and reproducible comparison across all evaluated methods, we follow established video summarization protocols~\citep{apostolidis2020performance,song2015tvsum}, using shot-based segmentation and constrained optimization for summary generation. All methods operate under the same summary budget of $L=15\%$. In addition to fixed 2-second segments, we evaluate a KTS-based setting, where Kernel Temporal Segmentation (KTS) partitions each video into content-adaptive shots according to visual changes, providing semantically coherent temporal units of variable duration. A detailed description of fragment-level scoring, 0/1 Knapsack summary generation, and the complete evaluation protocol is provided in Appendix Section~\ref{sec:app_eval_setup}. All experiments were conducted on a pc equipped with 1 NVIDIA A100-SXM4-40GB GPU and AMD EPYC 7742 64-Core CPUs.

\textbf{Methods.} We evaluate \mydata{} in both query-conditioned and standard video summarization settings. For query-conditioned evaluation, we include classical baselines---random and uniform fragment sampling (RS/US), K-means clustering (CK), and PoR (random frame scores)~\citep{apostolidis2020performance},  PoR-2s ( random score per 2-second segment), and PoR-KTS (random score per KTS shot)---together with a CLIP similarity baseline and recent methods including Prompt2Summs (P2S)~\citep{barbara2025prompts}, LGRLN~\citep{li2025language}, and FCSNA~\citep{patel2024interestsummariesqueryfocusedlong}, along with
QD-DETR~\citep{moon2023query} and UniVTG~\citep{lin2023univtg} in both zero-shot and supervised settings.

\textbf{Zero-shot MLLM evaluation.} Our main evaluation targets state-of-the-art Multimodal LLMs~\citep{google2026gemini36flash,anthropic2026fable5,zhu2025internvl3}, including GPT-5.6~\citep{openai2026gpt56}, Gemini 3.1 Pro~\citep{google2026gemini31pro}, Qwen 3.0~\citep{yang2025qwen3}, and InternVL3~\citep{zhu2025internvl3}. We introduce a zero-shot scoring interface where we consider two input settings. With \emph{local scene context}, the
MLLM receives the query and sampled frames from a single segment and
scores that segment independently. With \emph{global video context},
the MLLM receives the full video and the query, and scores each
segment in the context of the entire video. In both settings, we
evaluate two scoring granularities, fixed 2-second segments and
KTS-derived semantic shots. Each segment receives a relevance score
on a 1--5 scale. We map these scores to frame-level importance values
and use the same knapsack procedure to construct summaries under a
$15\%$ duration budget. Full prompts, model-specific settings, and
implementation details are provided in Appendix~\ref{sec:mllm_details}.

For standard video summarization, we additionally compare against representative supervised and unsupervised methods spanning recurrent, convolutional, reinforcement-learning, generative, LLM-based, and attention-based architectures.

\newcommand{\pr}[2]{{\tiny #1/#2/}} 
\begin{table}[t]
\centering
\caption{\textbf{Benchmarking query-conditioned video summarization methods.}
We evaluate query-conditioned summarization methods and MLLMs with
local scene context or full-video context. In both MLLM settings,
relevance is scored over fixed 2-second segments or KTS segments.
We report $F_1$ scores (\%) by category and overall. Underlining marks
the lowest-scoring category in each row. The last two columns report
overall normalized gain $G=(F_1-\mathrm{PoR})/(\mathrm{PoH}-\mathrm{PoR})$
using frame-level PoR and PoH as shared references, and approximate
95\% confidence intervals for overall $F_1$ across five splits. The final row counts each configuration’s lowest-F1 category across 24 configurations, including CLIP and excluding the PoR variants, PoH, and RS.}
\label{tab:category_results}

\resizebox{1.0\textwidth}{!}{%
\begin{tabular}{l|cccc|ccc}
\toprule
\textbf{Model} & \textbf{DV} & \textbf{TR} & \textbf{HLS}
& \textbf{EKR} & \textbf{Avg.}
& \shortstack{\textbf{Normalized}\\\textbf{gain $G$}}
& \shortstack{\textbf{Approx.\ 95\% CI}\\\textbf{for $F_1$ (\%)}} \\
\midrule

\multicolumn{8}{l}{\textbf{Baselines}} \\
PoR (Frame) & 50.25 & \underline{47.10} & 54.91 & 49.25
& \textbf{49.90} & $0.000$ & $[46.71,\,52.65]$ \\
PoR-2s & 48.59 & \underline{45.58} & 53.28 & 47.67
& \textbf{48.09} & $-0.123$ & $[45.03,\,51.15]$ \\
PoR-KTS & 43.85 & \underline{41.95} & 49.16 & 42.37
& \textbf{43.69} & $-0.422$ & $[41.72,\,45.66]$ \\
PoH & \underline{63.60} & 63.80 & 65.40 & 65.50
& \textbf{64.60} & $1.000$ & $[58.88,\,70.08]$ \\
RS & 23.1 & \underline{22.6} & 22.7 & 24.4
& \textbf{23.2} & $ -1.816$ & --- \\
CLIP & 28.4 & 30.3 & 31.7 & \underline{26.6}
& \textbf{29.2} & $-1.408$ & --- \\

\midrule
\midrule
\multicolumn{8}{l}{\textbf{SOTA query-conditioned methods}} \\
LGRLN & 47.36 & \underline{43.57} & 51.01 & 51.68
& \textbf{47.58} & $-0.158$ & $[42.37,\,52.79]$ \\
FCSNA & 56.24 & \underline{50.43} & 59.11 & 50.62
& \textbf{53.52} & $0.246$ & $[49.72,\,57.31]$ \\
QD-DETR (zero-shot) & 47.77 & \underline{46.89} & 52.44 & 47.62
& \textbf{48.15} & $-0.119$ & $[44.08,\,52.21]$ \\
QD-DETR (supervised) & 55.37 & 52.29 & 53.26 & \underline{51.65}
& \textbf{53.22} & $0.226$ & $[49.14,\,57.31]$ \\
UniVTG (zero-shot) & 43.36 & \underline{41.76} & 48.57 & 52.50
& \textbf{45.59} & $-0.293$ & $[39.56,\,51.63]$ \\
UniVTG (supervised) & 49.17 & \underline{47.88} & 55.82 & 50.41
& \textbf{50.01} & $0.007$ & $[47.65,\,52.36]$ \\

\midrule
\multicolumn{8}{l}{\textbf{P2S (LLM)}} \\
GPT-5.6-Sol & 55.47 & \underline{49.00} & 58.98 & 53.80
& \textbf{53.48} & $0.244$ & $[50.58,\,56.36]$ \\
Claude-Fable-5 & 52.22 & \underline{46.24} & 58.93 & 50.89
& \textbf{50.94} & $0.071$ & $[48.50,\,53.39]$ \\
Qwen3.6 27B & 50.34 & 50.50 & 52.41 & \underline{47.20}
& \textbf{50.02} & $0.008$ & $[44.34,\,55.71]$ \\
Qwen3-VL-8B & 50.53 & 47.28 & 56.40 & \underline{47.05} & \textbf{49.57} & $-0.022$ & $[43.83,\,55.31]$ \\
Gemini-3.6-Flash & 52.30 & \underline{44.51} & 56.82 & 49.91 & \textbf{49.86} & $-0.003$ & $[45.13,\,54.60]$ \\

\midrule
\multicolumn{8}{l}{\textbf{Scene-level MLLM -- 2s scoring}} \\
Qwen3-VL-8B & 59.08 & 47.50 & 59.07 & \underline{44.26}
& \textbf{52.01} & $0.144$ & $[48.69,\,55.33]$ \\
InternVL3-8B & 59.49 & \underline{48.61} & 61.16 & 57.93
& \textbf{55.78} & $0.400$ & $[51.72,\,59.83]$ \\
GPT 5.6 Luna & 59.98 & \underline{50.98} & 59.88 & 54.36
& \textbf{55.75} & $0.398$ & $[51.29,\,60.21]$ \\

\midrule
\multicolumn{8}{l}{\textbf{Scene-level MLLM -- KTS scoring}} \\
Qwen3-VL-8B & 52.84 & 50.46 & 61.14 & \underline{47.13}
& \textbf{52.06} & $0.147$ & $[47.76,\,56.35]$ \\
InternVL3-8B & 57.52 & \underline{46.52} & 58.36 & 55.72
& \textbf{53.59} & $0.251$ & $[49.60,\,57.58]$ \\
GPT 5.6 Luna & 56.08 & \underline{48.90} & 61.25 & 51.06
& \textbf{53.37} & $0.236$ & $[48.40,\,58.35]$ \\

\midrule
\midrule
\multicolumn{8}{l}{\textbf{Full-video MLLM -- 2s scoring}} \\
Gemini 3.1 Pro & 54.47 & \underline{51.54} & 57.90 & 57.53
& \textbf{54.67} & $0.324$ & $[49.69,\,59.66]$ \\
Qwen3-VL-8B & 52.24 & \underline{47.94} & 57.31 & 48.92
& \textbf{50.85} & $0.065$ & $[46.81,\,54.88]$ \\
InternVL3-8B & 50.20 & \underline{48.51} & 51.62 & 51.95
& \textbf{50.23} & $0.022$ & $[45.58,\,54.88]$ \\

\midrule
\multicolumn{8}{l}{\textbf{Full-video MLLM -- KTS scoring}} \\
Gemini 3.1 Pro & 55.14 & \underline{53.05} & 55.89 & 57.17
& \textbf{54.99} & $0.346$ & $[50.96,\,59.03]$ \\
Qwen3-VL-8B & 52.59 & 49.95 & 60.23 & \underline{48.92}
& \textbf{52.06} & $0.147$ & $[48.31,\,55.81]$ \\
InternVL3-8B & \underline{42.91} & 45.62 & 60.19 & 53.80
& \textbf{48.76} & $-0.078$ & $[42.37,\,55.16]$ \\

\midrule
\textbf{Lowest $F_1$ frequency}
& 1/24 (4.2\%) & \textbf{16/24 (66.7\%)} & 0/24 (0.0\%)
& 7/24 (29.2\%) & --- & --- & --- \\
\bottomrule
\end{tabular}%
}
\end{table}

\textbf{Results: query-conditioned summarization.}
As shown in Table~\ref{tab:category_results}, there are clear differences between the query
categories. Direct Visual (DV) and High-Level Semantics (HLS) generally
yield the strongest results. Temporal Reasoning (TR) is frequently the
most challenging category, and External Knowledge Reasoning (EKR) also
limits performance for several models. Supervised methods and zero-shot
MLLMs generally achieve higher $F_1$ scores than RS and CLIP. The
temporal reasoning gap persists when MLLMs receive the full video.
Across fixed 2-second and KTS scoring, TR has the lowest $F_1$ in four
of the six full-video configurations and scores below HLS in all six.
Even the strongest full-video TR result, 53.05\% for Gemini 3.1 Pro
with KTS scoring, falls 10.75 percentage points below the human
reference. When comparing random baselines, for example RS and PoR, the F1 gap between RS and frame-level PoR may partly reflect differences in how they construct summaries. RS samples fragments directly, and frame-level PoR averages random frame scores within each fragment before selecting fragments with knapsack under the same duration budget.

\noindent\textbf{The same pattern appears in the rank-correlation results.} When comparing predicted and human importance rankings
using Spearman's $\rho$ and Kendall's $\tau$,
Temporal Reasoning (TR) has the lowest correlation
on both metrics in 10 of 23 configurations (43.5\%),
more often than any other category. These include recent query-conditioned methods and MLLMs using scene-level or full-video input (Appendix Table~\ref{tab:query-category-rank}). For additional category-level results, paired significance tests against PoR, and
scoring-granularity analysis we refer the reader to   Appendix~\ref{app:query-summarization-results}.

\textbf{Results: standard summarization.}
As shown in Table~\ref{tab:dataset_metrics_standard}, we benchmark a selection of supervised and unsupervised methods, alongside classical baselines and modern zero-shot vision-language models.  Comparatively, our dataset proves to be the most challenging benchmark for existing models, as evidenced by the \textbf{lowest average improvement over the random baseline (PoR)}. While state-of-the-art methods typically achieve gains of +10 to +12 points on legacy datasets like SumMe and TVSum, these margins are significantly curtailed on our benchmark, with average improvements falling below +5 points. This reduced margin---despite a lower random floor
and higher human consensus---highlights a generalization
gap, particularly for CNN- and RL-based architectures,
which frequently perform below the random
frame-score baseline. Conversely, the relative success of attention-based models suggests that global temporal modeling is a prerequisite for navigating the high visual entropy and multi-domain diversity inherent in our benchmark. 

\noindent\textbf{The same pattern appears in the rank-correlation results. } Among ~\mydata{}, TVSum, and SumMe, \mydata{} yields the lowest
human-normalized Spearman's $\rho$ and Kendall's $\tau$ for 13 of 17
methods (76.5\%), suggesting that matching human importance rankings
is more challenging on \mydata{} for most of the evaluated methods (Appendix Table~\ref{tab:standard-gain-ci-rank}). Appendix~\ref{app:standard-summarization-results} provides normalized
$F_1$ gains, confidence intervals across splits, and a cross-dataset
comparison of agreement with human importance rankings.

\begin{table}[t]
\centering
\caption{\textbf{SOTA video summarization performance relative to PoR.} F1 improvements ($\Delta$) are measured against the random baseline (PoR). \colorbox{red!40}{Red} and \colorbox{yellow!40}{yellow} mark the lowest and second-lowest gains for each method, respectively. ~\mydata{} yields the smallest average gains despite the highest human agreement (PoH), highlighting a performance gap for current methods.}

\label{tab:dataset_metrics_standard}
\resizebox{1.0\textwidth}{!}{%
\begin{tabular}{c| l c | c c c | c | c}
\hline
\textbf{Supervision} & \textbf{Method}\small{(Year)} & \textbf{Type} 
& \multicolumn{3}{c|}{\underline{~\mydata{} \textbf{(Ours)}}} 
& \underline{\textbf{SumMe}} 
& \underline{\textbf{TVSum}} \\

& & 
& \textbf{Prec.} 
& \textbf{Rec.} 
& $\mathbf{F_1}\tiny{(\Delta)}$ 
& $\mathbf{F_1}\tiny{(\Delta)}$ 
& $\mathbf{F_1}\tiny{(\Delta)}$ \\
\hline

\multirow{2}{*}{Baselines} 
& PoR~\citep{apostolidis2020performance} & Random 
& 54.5 & 54.5 & 54.5 & 44.9 & 58.6 \\

& PoH~\citep{apostolidis2020performance} & Human 
& 61.55 & 61.51 & 61.53 & 55.3 & 54.8 \\ 
\hline 

\multirow{4}{*}{Heuristics} 
& RS & Sampling 
& 22.77 & 25.02 & 23.82 & 36.97 & 18.63 \\
& US & Sampling 
& 22.93 & 13.26 & 16.23 & 29.99 & 12.01 \\

& CK & Clustering 
& 15.48 & 16.45 & 15.95 & 31.58 & 5.02 \\
\hline \hline

\multirow{7}{*}{Supervised}

& DR-DSN\tiny{sup}\small{(2017)}~\citep{zhou2017reinforcevsumm} & RL + LSTM 
& 32.34 & 32.22 & \cellcolor{red!40}32.28\tiny{(-22.2)} & \cellcolor{yellow!40}41.4\tiny{(-3.5)} & 57.6\tiny{(-1.0)} \\

& VASNet\small{(2018)}~\citep{fajtl2018summarizing} & Self-Attention 
& 52.02 & 52.42 & \cellcolor{red!40}52.22\tiny{(-2.3)} & 49.63\tiny{(+4.7)} & \cellcolor{yellow!40}61.43\tiny{(+2.83)} \\

& SUM-FCN\small{(2018)}~\citep{rochan2018video} & CNN 
& 53.48 & 59.78 & \cellcolor{yellow!40}56.42\tiny{(+1.9)} & 47.5\tiny{(+2.6)} & \cellcolor{red!40}56.8\tiny{(-1.8)} \\

& DSNet\small{(2020)}~\citep{zhu2020dsnet} & CNN + Attention 
& 63.0 & 55.8 & \cellcolor{yellow!40}59.2\tiny{(+4.7)} & 51.18\tiny{(+6.3)} & \cellcolor{red!40}62.5\tiny{(+3.9)} \\

& PGL-SUM\small{(2021)}~\citep{9666088} & PE + Attention 
& 54.86 & 53.97 & \cellcolor{red!40}54.4\tiny{(-0.1)} & 55.6\tiny{(+10.7)} & \cellcolor{yellow!40}61.0\tiny{(+2.4)} \\

& STVT\small{(2023)}~\citep{hsu2023video} & Attention 
& 56.9 & 62.74 & \cellcolor{red!40} 59.64\tiny{(+5.1)} &   55.1\tiny{(+10.2)} & \cellcolor{yellow!40} 67.1\tiny{(+8.5)} \\

& CSTA\small{(2024)}~\citep{son2024csta} & CNN + Attention 
& 54.4 & 54.6 & \cellcolor{yellow!40}54.5\tiny{(+0.0)} & 51.5\tiny{(+6.6)} & \cellcolor{red!40}53.8\tiny{(-4.8)} \\

& SummDiff\small{(2025)}~\citep{kim2025summdiff} & Diffusion model & 56.18 & 55.95 & 56.05\tiny{(+1.55)} & - & - \\

& V2Xum-LLM\small{(2025)}~\citep{hua2025v2xum} & Multimodal LLM & 40.19 & 39.93 & 40.04\tiny{(-14.46)} & - & - \\

& LLMVS\small{(2025)}~\citep{lee2025video} & LLM + Attention & 55.62 & 55.64 & 55.62\tiny{(+1.12)} & - & - \\

\hline 

\multirow{7}{*}{Unsupervised}  
& SUM-GAN-AAE\small{(2020)}~\citep{apostolidis2019unsupervised} & VAE + Attention 
& 53.7 & 55.3 & \cellcolor{red!40}53.76\tiny{(-0.7)} & 48.9\tiny{(+4.0)} & \cellcolor{yellow!40}58.3\tiny{(-0.3)} \\

& AC-SUM-GAN\small{(2021)}~\citep{apostolidis2020ac} & GAN + RL
& 55.9 & 56.0 & \cellcolor{red!40}55.95\tiny{(+1.5)} & 50.8\tiny{(+5.9)} & \cellcolor{yellow!40}60.6\tiny{(+2.0)} \\

& CA-SUM\small{(2022)}~\citep{10.1145/3512527.3531404} & Contrastive + Attention 
& 57.4 & 57.0 & \cellcolor{yellow!40}57.2\tiny{(+2.7)} & 51.1\tiny{(+6.2)} & \cellcolor{red!40}61.1\tiny{(+2.5)} \\

& Uformer\small{(2022)}~\citep{chen2022video} & U-Transformer 
& 63.22 & 56.14 & \cellcolor{yellow!40}59.43\tiny{(+4.9)} & 53.9\tiny{(+9.0)} & \cellcolor{red!40}63.0\tiny{(+4.4)} \\

& RS-SUM\small{(2023)}~\citep{mehryar2023icip} & Self-Attention
& 55.55 & 55.56 & \cellcolor{red!40}55.55\tiny{(+1.1)} & 52.0\tiny{(+7.1)} & \cellcolor{yellow!40}61.4\tiny{(+2.8)} \\

& SegSum\small{(2025)}~\citep{10904447} & Temp Seg + Attn 
& 58.62 & 58.46 & \cellcolor{yellow!40}58.52\tiny{(+4.0)} & 54.0\tiny{(+9.1)} & \cellcolor{red!40}62.0\tiny{(+3.4)} \\ 

& mpA\_uvS\small{(2025)}~\citep{xin2025mpa} & Attention 
& 60.4 & 59.76 & \cellcolor{yellow!40}60.08\tiny{(+5.6)} & 52.8\tiny{(+7.9)} & \cellcolor{red!40}63.0\tiny{(+4.4)} \\                                 
\hline 
Zero-shot 
& \textit{Prompts2Summs}\small{(2025)}~\citep{barbara2025prompts} & LLM+VidLM 
& 58.07 & 58.14 &  \cellcolor{red!40}58.1\tiny{(+3.6)} & 56.84\tiny{(+11.9)} & \cellcolor{red!40}62.22\tiny{(+3.6)} \\
\hline

\end{tabular}
}
\end{table}


\section{Limitations and Conclusion}

\textbf{Limitations.}
~\mydata{} is designed as a dense evaluation benchmark for intent-aware video summarization. In constructing the dataset, we intentionally prioritized annotation quality, multi-annotator coverage, and reasoning-oriented query design over raw scale. As a result, although the current release already spans multiple domains and query types, it does not yet cover the full diversity of real-world video sources, user intents, or deployment settings. SumReason covers fewer videos than large-scale video benchmarks and samples a limited range of reasoning queries. Expanding the dataset would help assess how consistently the observed temporal reasoning gap appears across video domains and query types. We view scaling the benchmark in both video count and query breadth as a natural direction for future work. 

\textbf{Conclusion.}
We introduced ~\mydata{}, a benchmark for standard and reasoning-intensive query-conditioned video summarization. Its query hierarchy spans Direct Visual Understanding, Temporal Reasoning, High-Level Semantic Understanding, and External Knowledge Reasoning, enabling controlled evaluation of how user intent changes which content should be summarized. Our experiments show that modern MLLMs perform comparatively well on visually and semantically grounded queries, while Temporal Reasoning remains a persistent bottleneck across both fixed 2-second and KTS-based temporal segmentation. These findings describe how the evaluated MLLMs performed on SumReason under the tested input and scoring settings. Whether the same pattern holds across other MLLMs and tasks remains an open question. The large divergence between standard and query-conditioned summaries further demonstrates that user queries can fundamentally redefine temporal relevance rather than simply refine generic saliency. We hope \mydata{} supports the development of video summarization systems that better align with complex user intent.

\section*{Author Contributions}

Mario Barbara led the project, including its conceptualization,
benchmark design, dataset collection and curation, annotation
protocol, methodology, experimental design and implementation,
evaluation, statistical analysis, interpretation of results. Amir Mallak and Amit Kuperminz contributed to the implementation
and evaluation of video summarization methods. Amir Mallak
additionally contributed to the methodology, experimental design,
data refinement, and analysis of results. Giries Abu Ayoub contributed to the experimental evaluation
and analysis of results. All authors reviewed the dataset, data collection procedures,
experimental results, and analyses, and provided feedback
throughout the project. Alaa Maalouf supervised the research, providing scientific
guidance, methodological feedback, brainstorming and critical review processes throughout, writing/proofreading, and oversight throughout
the project.

\section*{Acknowledgment}

We acknowledge support from the Neubauer Family Foundation
and the MAOF Fellowship of the Council for Higher Education. Generative AI tools assisted with language editing and
identifying potentially relevant related work. The authors
conceived the research questions, designed the benchmark
and annotation protocol, conducted the experiments,
performed and verified the analyses, and determined
the interpretations and conclusions presented in this paper.
All AI-assisted text and suggested references were reviewed
and verified by the authors, who take full responsibility for the manuscript and its reported results. Our dataset, ~\mydata{}, including queries, human annotations, metadata, and evaluation resources, is publicly available at \href{https://github.com/mario998-hash/SumReason}{\textcolor{blue}{the GitHub page}}. An archived version of the dataset is available at \href{https://doi.org/10.5281/zenodo.25482054}{\textcolor{green}{DOI}} The original videos are not redistributed.

\section*{Ethics Statement}

\textbf{Annotator safety and human annotation.}
The annotation task involved standard, benign video content and excluded violent, explicit, graphic, traumatic, or otherwise sensitive material. Annotators were therefore not intentionally exposed to content expected to pose psychological or physical risk, and we regard the annotation procedure as minimal risk. Annotators received task-specific training, were instructed to prioritize annotation quality over speed, and all annotations were reviewed through the quality-control procedure described in the manuscript.

\textbf{Dataset use and media distribution.}
\mydata{} is intended solely as a non-commercial academic benchmark for research on video summarization and related video-understanding methods, following the distribution practice of established benchmarks such as SumMe and TVSum. Our release contains only the annotations we created, including importance scores, queries, metadata, and evaluation resources. We do not host, store, or redistribute the underlying videos, extracted frames, or other copyrighted media. Instead, researchers will be provided with scripts and source identifiers for retrieving videos directly from their original YouTube locations. This design preserves the original hosting platform and content creators' control over availability while avoiding redistribution of copyrighted media. Videos that are removed or made unavailable by their original owners are not redistributed by us.

\textbf{Intended use and limitations.}
The benchmark is designed for evaluating video summarization systems and should not be interpreted as assessing the safety, reliability, or broader reasoning ability of a model beyond the tasks represented in \mydata{}. Agreement with human annotations indicates consistency with the benchmark's summarization criteria, not general factual correctness or safety.

\bibliographystyle{unsrtnat}


\clearpage
\appendix
\section{Legacy Benchmarks Comparison}\label{sec:app_comp}

\begin{table}[ht]
\centering
\caption{\textbf{Comprehensive comparison of video summarization benchmarks}. Our dataset ~\mydata{} provides a unique balance of diverse content and query-conditioned annotations.}
\label{tab:comprehensive_vidsum}
\small
\setlength{\tabcolsep}{4pt} 
\resizebox{1.0\textwidth}{!}{%
\begin{tabular}{|l|l|c|c|l|l|c|}
\hline
\textbf{Modality} & \textbf{Dataset} & \textbf{\#Videos (\#Queries)} & \textbf{Dur. (min)} & \textbf{Content} & \textbf{Annotation Type} & \textbf{\# Annot.} \\ \hline
\multirow{9}{*}{Video} & SumMe & 25 & 1--6 & Holidays, Events & Key-fragments & 15--18 \\ \cline{2-7} 
 & TVSum & 50 & 2--10 & News, How-to & Shot scores & 20 \\ \cline{2-7} 
 & OVP & 50 & 1--4 & Documentary & Key-frames & 5 \\ \cline{2-7} 
 & YouTube & 50 & 1--10 & Cartoons, Sports & Key-frames & 5 \\ \cline{2-7} 
 & CoSum & 51 & $\sim$4 & Sports, Events & Key-fragments & 3 \\ \cline{2-7} 
 & MED & 160 & 1--5 & Various genres & Importance scores & 1--4 \\ \cline{2-7} 
 & VTW & 2000 & 1.5 (avg) & Highlights & Highlight scores & -- \\ \cline{2-7} 
 & LoL & 218 & 30--50 & Gaming (eSports) & Key-fragments & 1 \\ \cline{2-7} 
 & \cellcolor{highlight} \textbf{\mydata{} (Std)} & \cellcolor{highlight} \textbf{25} & \cellcolor{highlight} \textbf{4 (avg)} & \cellcolor{highlight} \textbf{Multi-domain*} & \cellcolor{highlight} \textbf{Shot scores} & \cellcolor{highlight} \textbf{10} \\ \hline
\multirow{5}{*}{\shortstack[l]{Video \\ \;\;+ \\ Text}} & QFVS & 4 (180) & 180--300 & Vlogs & Shot labeling & 1 \\ \cline{2-7} 
& VidSum-Reason & 9 (20) & 2-6 & Sports, DIY, CGI & Shot scores & 1 \\ \cline{2-7} 
 & RAD & 200 (200) & 2--3 & Various genres & Shot scores & 5 \\ \cline{2-7} 
 & RAD-based & 4 (190) & 2--3 & Various genres & Shot scores & 5 \\ \cline{2-7} 

 & \cellcolor{highlight} \textbf{\mydata{} (Query)} & \cellcolor{highlight} \textbf{37 (60)} & \cellcolor{highlight} \textbf{4 (avg)} & \cellcolor{highlight} \textbf{Multi-domain*} & \cellcolor{highlight} \textbf{Shot scores} & \cellcolor{highlight} \textbf{10} \\ \hline
\end{tabular}
}
\begin{flushleft}
\footnotesize *Includes Sports, Vlogs, How-to's, CGI, First-person, and Drone POV.
\end{flushleft}

\end{table}

\subsection{Descriptive Comparison}

\textbf{Comparison of video summarization benchmarks.} Table \ref{tab:comprehensive_vidsum} provides a comparative overview of existing video summarization benchmarks against our proposed ~\mydata{} dataset. While classical datasets such as SumMe and TVSum offer high annotator density, they lack the textual modality required for query-conditioned tasks. Conversely, existing query-focused benchmarks like QFVS and RAD are limited by either a very small number of unique videos or a narrow domain of content (primarily egocentric vlogs). Our dataset bridges this gap by offering a diverse range of categories—including drone footage, CGI, and first-person perspectives—which are not present in legacy benchmarks. Furthermore, by providing 10 annotators per video, we ensure a significantly higher level of ground-truth reliability compared to the single-annotator labels found in QFVS, making our benchmark a more rigorous testbed for modern vision and large-language models.

\textbf{VidSum-Reason.} Our closest predecessor introduced reasoning-oriented queries in four categories, primarily as a proof of concept for its summarization method rather than a standalone dataset. It contains 9 videos and 20 video-query pairs, scored by one annotator and reviewed by two others. Its 1–5 scores combine query relevance with general video importance: query-irrelevant segments are scored for narrative importance. Furthermore, it was not evaluated against MLLMs or query based methods, and places less emphasis on systematically evaluating complex temporal reasoning. In contrast, ~\mydata{} has 37 videos, 60 pairs, and ten independent annotations per query, separates query relevance from query-independent importance, and uses a differentiated DV/TR/HLS/EKR taxonomy to analyze reasoning-specific performance.

\subsection{Comparison with Large-scale video Benchmarks}\label{sec:app_relatedwork}

In this section, we compare ~\mydata{} with large-scale benchmarks, specifically, S-VideoXum~\citep{mylonas2025sd}, QVHighlights~\citep{lei2021detecting}, VideoXum~\citep{lin2023videoxum}, and Mr.\ HiSum~\citep{sul2023mr} along three dimensions: task design, annotation, and evaluation. The comparison focuses on how each benchmark defines relevance and what its reference annotations allow models to be evaluated on.

\textbf{S-VideoXum.}
S-VideoXum contains approximately 12,000 videos with ten script–summary pairs per video. The scripts are generated by a multimodal language model from existing human summaries and guide the selection of video segments. In \mydata{}, we formulate reasoning queries independently of the reference summaries and collect human relevance judgments for each query.

\textbf{QVHighlights.}
QVHighlights contains approximately 10,000 videos and 10,000 natural-language queries. It annotates relevant moments and assigns five-point saliency scores to query-relevant clips for moment retrieval and highlight detection. ~\mydata{} evaluates duration-constrained extractive summaries against multiple human references and reports performance by reasoning category.

\textbf{VideoXum.}
VideoXum contains approximately 14,000 videos and 140,000 aligned visual–textual summary pairs. Its textual summaries describe the content selected for the visual summaries, supporting cross-modal summarization and evaluation of semantic alignment. In \mydata{}, a natural-language query specifies what the summary should capture. The benchmark also measures how query-conditioned selections differ from selections based on general video importance.

\textbf{Mr.\ HiSum.}
Mr.\ HiSum contains approximately 32,000 videos with frame-importance labels derived from aggregated viewer replay behavior. These labels identify frequently replayed content for query-independent highlight detection and summarization. \mydata{} collects human judgments of segment relevance to specific queries, including those that require temporal reasoning or external knowledge.

\subsection{~\mydata{} Diversity Analysis}
\label{sec:diversity_analysis}

To evaluate the robustness and breadth of our dataset ~\mydata{}, we perform a multi-faceted diversity analysis comparing our benchmark against established video datasets, namely SumMe and TVSum. A diverse dataset is critical for ensuring that models learn generalized reasoning patterns rather than over-fitting to narrow visual domains. 

Our analysis is structured across three primary dimensions:
\begin{itemize}[nosep]
    \item \textbf{Visual and semantic coverage}: We utilize t-SNE projections of CLIP-based ~\citep{radford2021learning} video and query embeddings to visually inspect the distribution of our data within the feature space.
    \item \textbf{Effective complexity}: We employ the \textbf{Vendi Score} ~\citep{friedman2022vendi} to calculate the number of effectively independent semantic concepts present in each benchmark.
    \item \textbf{Distributional Shift:} We compute the \textbf{Fréchet Video Distance (FVD)} to mathematically quantify the novelty of ~\mydata{} relative to legacy temporal-visual priors.
\end{itemize}

\begin{figure}[t]
    \centering
    \begin{subfigure}{0.48\textwidth}
        \centering
        \includegraphics[width=\linewidth]{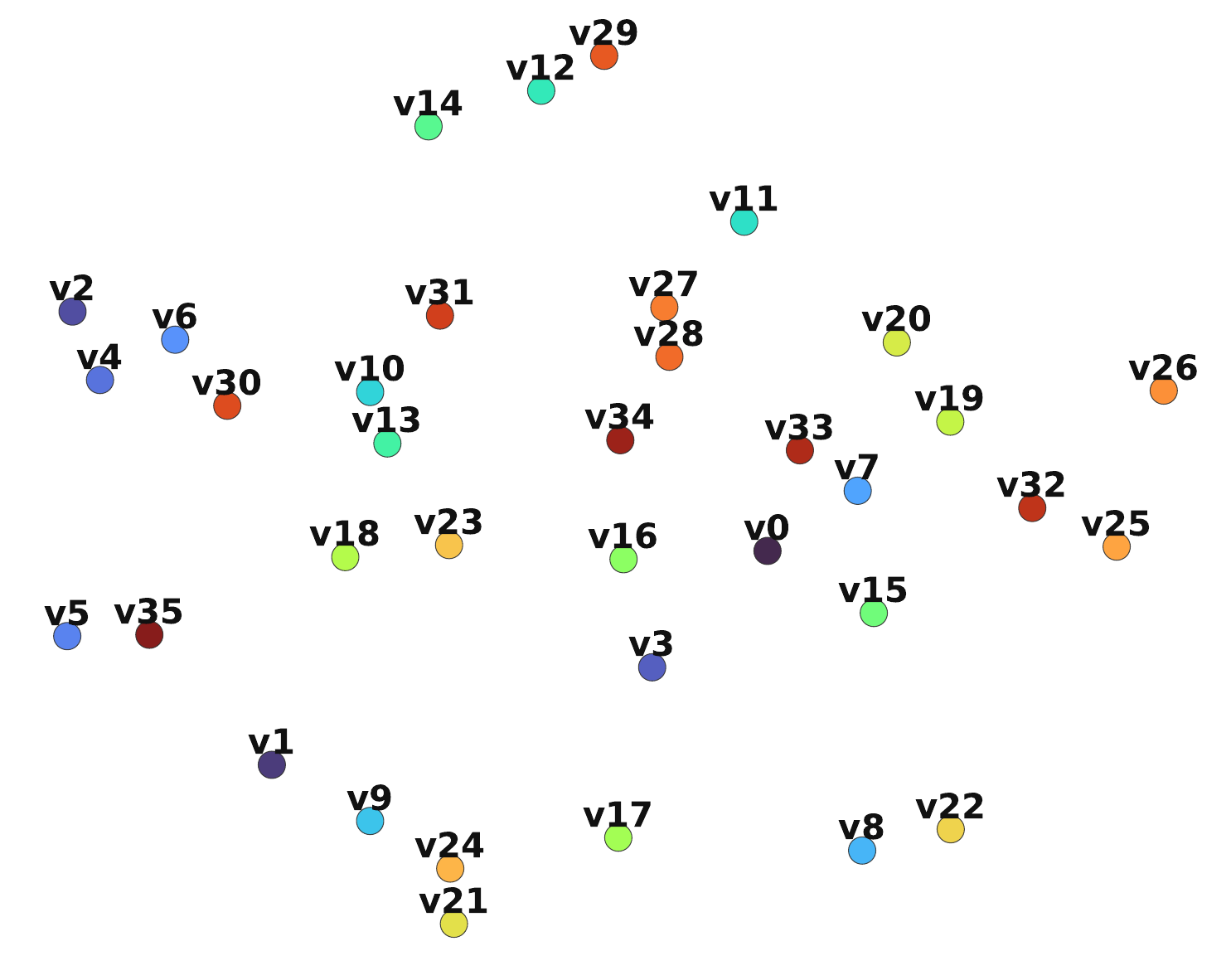}
        \caption{\mydata{} (Ours)}
        \label{fig:tsne_vidsum}
    \end{subfigure} \hfill
    \begin{subfigure}{0.48\textwidth}
        \centering
        \includegraphics[width=\linewidth]{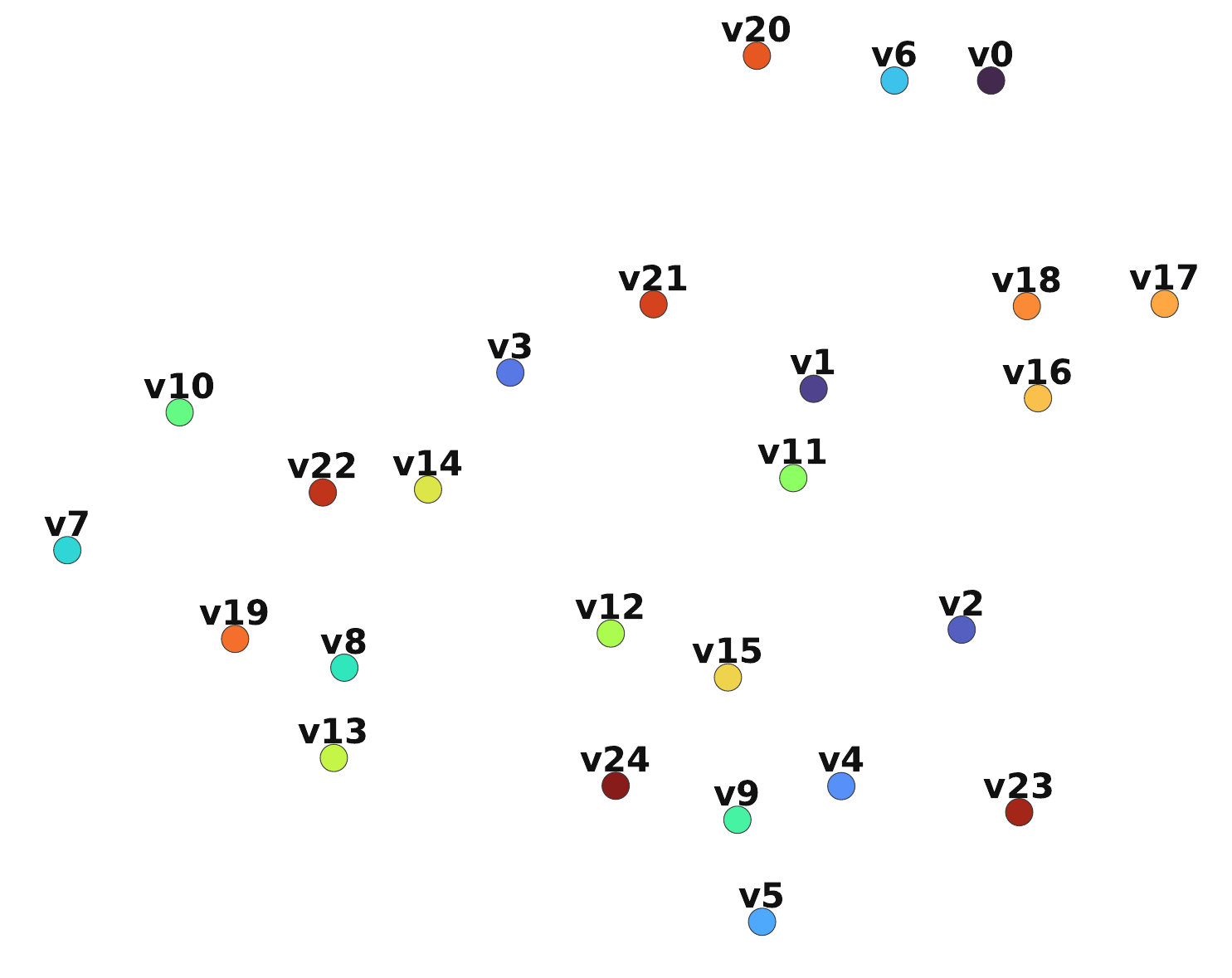}
        \caption{SumMe}
        \label{fig:tsne_summe}
    \end{subfigure}

    \vspace{10pt} 

    \begin{subfigure}{0.48\textwidth}
        \centering
        \includegraphics[width=\linewidth]{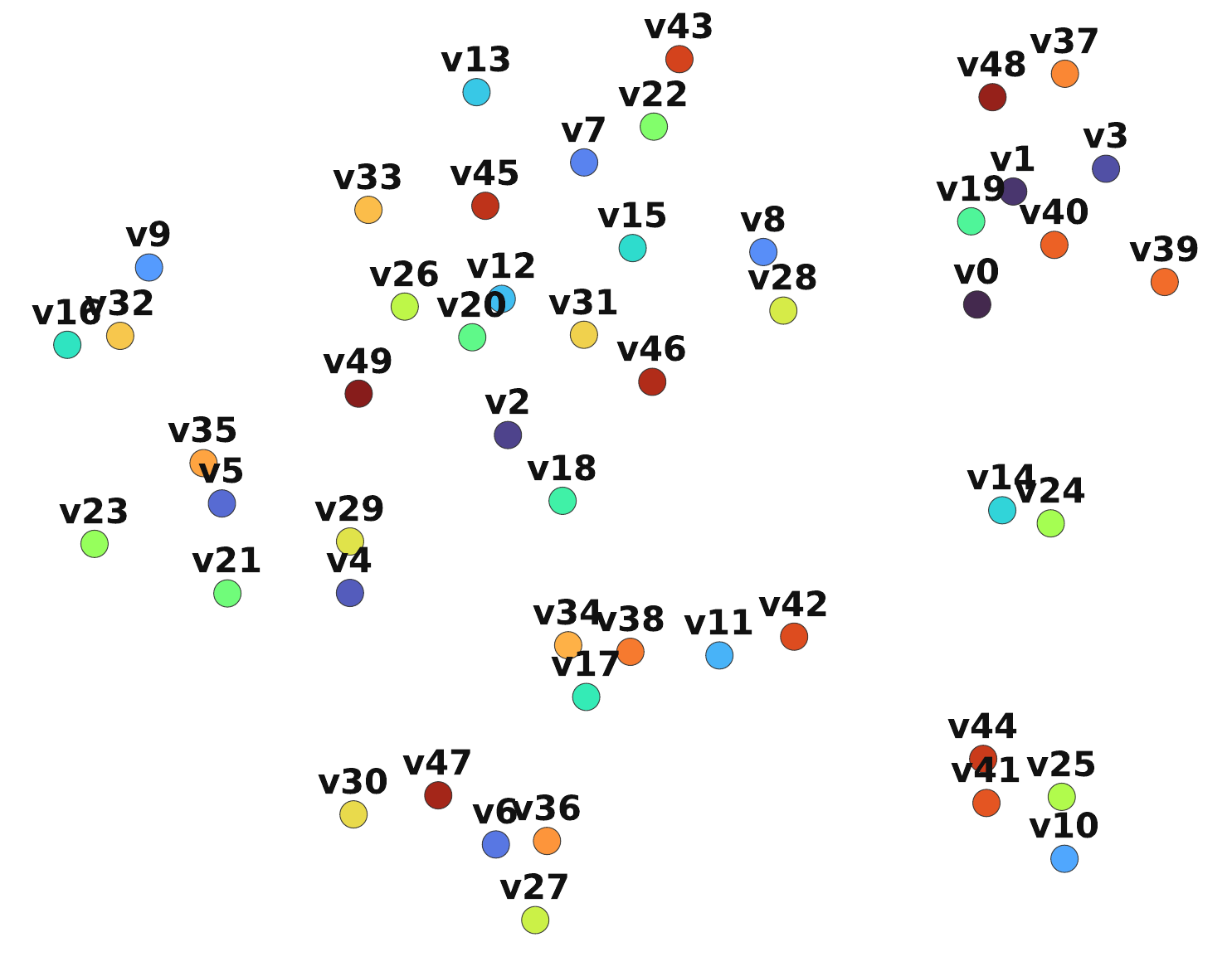}
        \caption{TVSum}
        \label{fig:tsne_tvsum}
    \end{subfigure} \hfill
    \begin{subfigure}{0.48\textwidth}
        \centering
        \includegraphics[width=\linewidth]{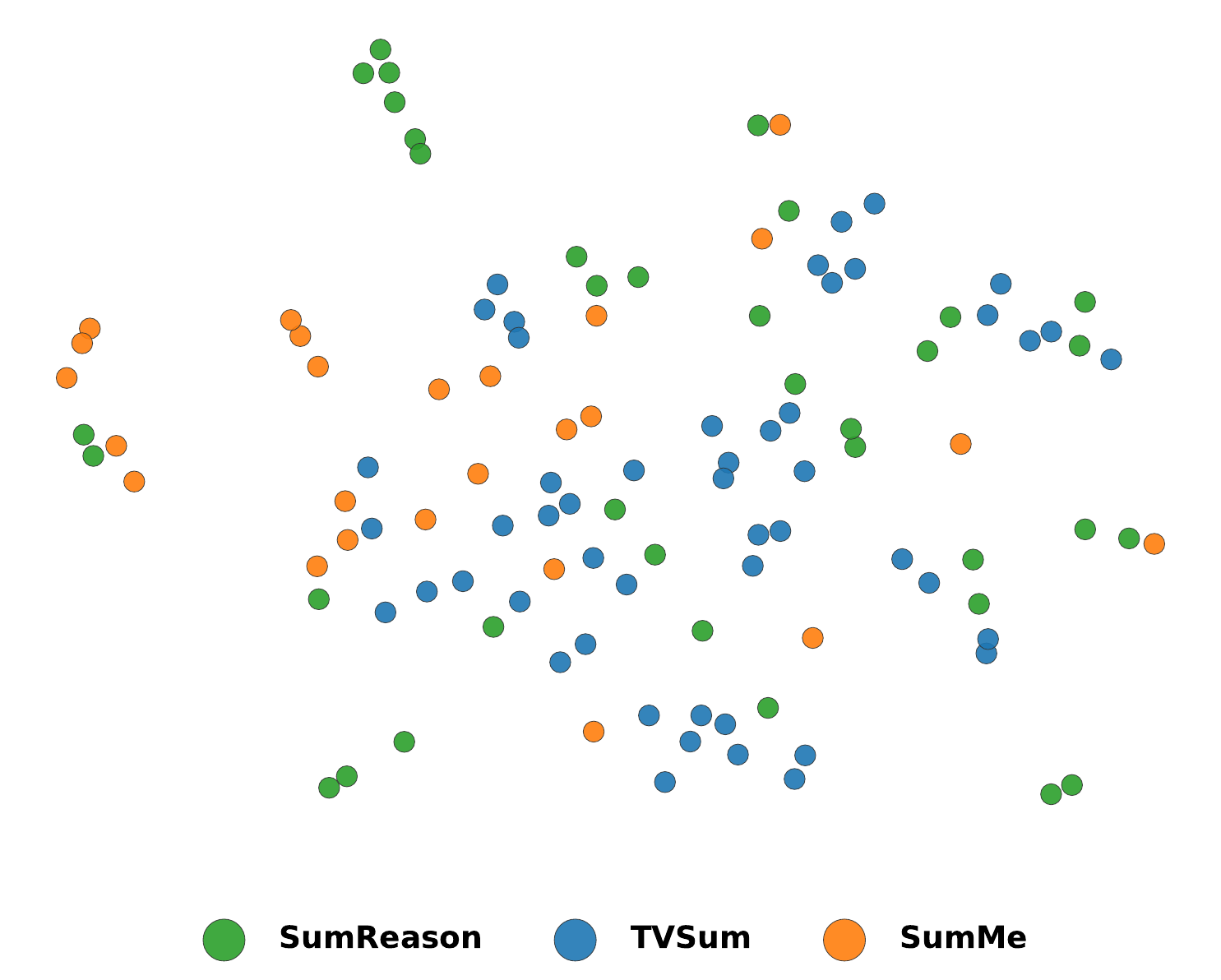}
        \caption{Shared Semantic Space}
        \label{fig:tsne_combined}
    \end{subfigure}

    \caption{\textbf{Visual semantic analysis.} Subfigures (a-c) show individual CLIP embedding distributions. Subfigure (d) projects all datasets into a shared manifold, highlighting that \mydata{} spans a significantly larger and more diverse area of the feature space than legacy benchmarks.}
    \label{fig:semantic_manifold_grid}
\end{figure}

\textbf{Video semantic representation.} To analyze the thematic distribution of the datasets, we first map each video into a high-dimensional semantic space. Given that ~\mydata{} focuses on complex reasoning, we require a representation that captures more than just low-level textures. We utilize the \textbf{CLIP (ViT-L/14)} ~\citep{radford2021learning} model as a feature extractor. Specifically, we extract frame-level embeddings and apply \textbf{temporal mean-pooling} to generate a single, global feature vector for each video, thus capturing the intersection of visual content and high-level semantic concepts. 

\textbf{Visualizing videos semantic manifold.} To qualitatively assess the coverage of these embeddings, we project the high-dimensional CLIP vectors onto a 2D plane using \textbf{t-SNE}. As illustrated in Figure~\ref{fig:semantic_manifold_grid}, the distribution of \mydata{} is notably more expansive and uniform than that of legacy benchmarks. 

While SumMe and TVSum (Figures~\ref{fig:tsne_summe} and~\ref{fig:tsne_tvsum}) exhibit dense, localized clusters—suggesting a repetition of specific visual themes—\mydata{} spans multiple disjoint regions across the feature space. This broad dispersion confirms the high semantic variance of our data, stemming from our diverse category selection, which includes fast-paced sports, narrative-driven vlogs, and structured CGI environments. Furthermore, the shared projection in Figure~\ref{fig:tsne_combined} highlights that our dataset does not merely replicate existing visual distributions but significantly expands the semantic frontier of video summarization research.

 \textbf{Visualizing queries semantic manifold.} To investigate the latent structure and diversity of the textual queries in \mydata{}, we analyze their distribution in a high-dimensional semantic manifold. We utilize the CLIP text encoder to extract embeddings from the queries and apply t-SNE to project them into a two-dimensional space. 

\begin{figure}[t]
    \centering
    \includegraphics[width=0.7\linewidth]{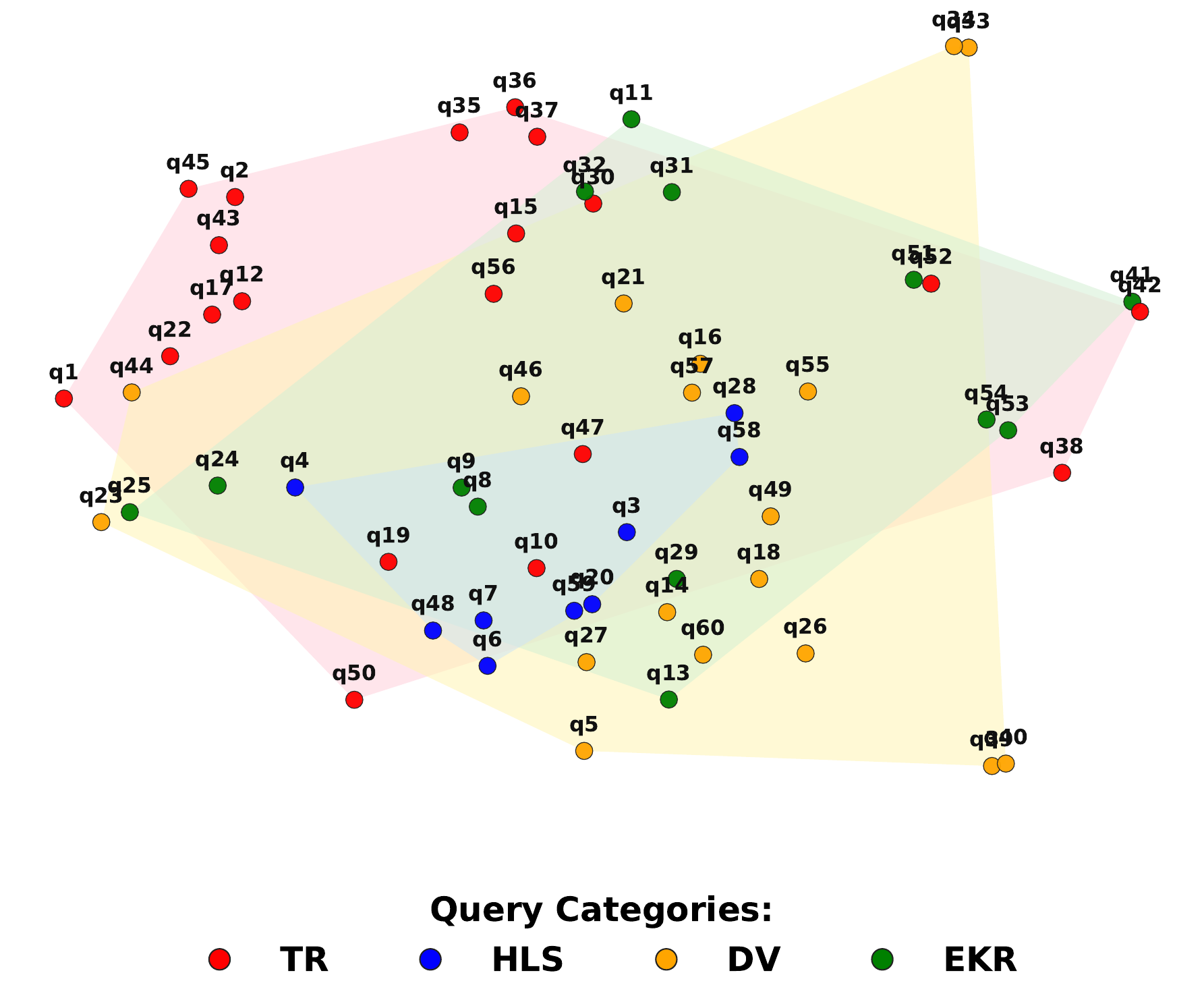}
    \caption{\textbf{T-SNE projection of query embeddings.} Points represent individual queries color-coded by reasoning category. The broad dispersion across categories highlights the semantic complexity and variety of the textual instructions in our benchmark.}
    \label{fig:query_tsne}
\end{figure}

As shown in Figure~\ref{fig:query_tsne}, queries are color-coded by their respective reasoning categories: Direct Visual (DV), Temporal Reasoning (TR), High-Level Semantic (HLS) and External Knowledge Reasoning (EKR). The absence of tight, isolated clusters across these categories indicates high semantic variance and suggests that the reasoning challenges are not tied to specific linguistic templates. This broad distribution ensures that models must understand the underlying semantics of the query rather than relying on shallow textual correlations.

\textbf{Quantitative diversity analysis.}
To provide a rigorous, objective measure of the diversity of ~\mydata{} relative to legacy benchmarks, we evaluate three key metrics: Vendi score, average Cosine Similarity, and Fréchet Video Distance (FVD).

\textbf{Effective diversity via Vendi score.}  Vendi score~\citep{friedman2022vendi} is an unsupervised metric used in ~\citep{jalali2024conditional, ospanov2024statistical} that measures "unique" elements in a dataset.

Given a positive semi-definite similarity matrix $K \in \mathbb{R}^{n \times n}$ representing the pairwise cosine similarities of our $n$ videos (where $K_{i,i}=1$), we normalize $K$ to obtain a density matrix $P = K/n$. The Vendi Score ($VS$) is then defined as the exponential of the \textit{von Neumann} entropy of $P$:
\begin{equation}
    VS(K) = \exp \left( -\sum_{i=1}^{n} \lambda_i \ln \lambda_i \right)
\end{equation}
where $\lambda_i$ are the eigenvalues of $P$. In this framework, if all videos in a dataset are identical, the Vendi Score is $1$; if all videos are perfectly orthogonal (sharing zero similarity), the score is $n$. 

For the 37 videos in ~\mydata{}, we achieve a Vendi Score of \textbf{7.1}. This score is particularly significant given the scale of the dataset; it implies that our benchmark is composed of roughly seven entirely independent semantic clusters. In contrast to legacy datasets that often suffer from high redundancy, this result confirms that \mydata{} spans a broad, multi-modal manifold rather than repeating a few narrow visual themes. As shown in Table~\ref{tab:app_diversity}, our dataset provides a higher concentration of unique semantic concepts compared to both SumMe and TVSum, establishing it as a more diverse and challenging benchmark for video reasoning.

\textbf{Embedding dispersion via cosine similarity.} To complement the Vendi Score, we evaluate the intra-dataset dispersion by computing the average pairwise cosine similarity between all video embeddings within each benchmark. For a dataset with $n$ videos, we calculate the mean similarity as:
\begin{equation}
    \text{Sim}_{avg} = \frac{1}{n(n-1)} \sum_{i \neq j} \frac{v_i \cdot v_j}{\|v_i\| \|v_j\|}
\end{equation}
As presented in Table~\ref{tab:app_diversity}, \mydata{} exhibits the lowest average cosine similarity (\textbf{0.59 $\pm$ 0.10}), significantly outperforming SumMe (0.65) and TVSum (0.71). This lower similarity threshold implies that the videos in our benchmark are semantically more distant from one another, covering a broader range of visual and narrative concepts. This statistical evidence aligns with our t-SNE visualizations, confirming that \mydata{} provides a more heterogeneous and challenging environment for evaluating video reasoning models.

\textbf{Distributional novelty via FVD.} To quantify the novelty of ~\mydata{} relative to existing benchmarks, we compute the \textbf{Fréchet Video Distance (FVD)}~\citep{unterthiner2018towards}. This metric measures the 2-Wasserstein distance between two multivariate Gaussians, $(\mu_1, \Sigma_1)$ and $(\mu_2, \Sigma_2)$, representing the feature distributions of the respective datasets. Unlike spatial-only metrics, we utilize a \textbf{3D-ResNet (R3D)}~\citep{hara2018can,du2021revisiting,tran2018closer} backbone pre-trained on \textbf{Kinetics-400}~\citep{kay2017kinetics} to extract comprehensive spatio-temporal features:

\begin{equation}
d^2 = \underbrace{\|\mu_1 - \mu_2\|^2_2}_{\text{Centroid Shift}} + \underbrace{\text{Tr}(\Sigma_1 + \Sigma_2 - 2(\Sigma_1^{1/2} \Sigma_2 \Sigma_1^{1/2})^{1/2})}_{\text{Geometric Deformation}}
\end{equation}

The \textit{Centroid Shift} represents the average difference in semantic and motion content, while the \textit{Geometric Deformation} accounts for variances in temporal correlation and feature-space orientation. Given our sample size ($N=37$), we apply Tikhonov regularization ($\Sigma + \epsilon I$ with $\epsilon=10^{-6}$) to ensure numerical stability during the computation of the covariance square roots.

The FVD scores shown in Table~\ref{tab:app_diversity} demonstrate that ~\mydata{} is not a redundant subset of legacy benchmarks:
\begin{itemize}[leftmargin=*,nosep]
    \item \textbf{OOD Challenge:} The significant distance from SumMe (186.44) confirms a major out-of-distribution (OOD) shift in motion dynamics and narrative structure.
    \item \textbf{Feature Space Expansion:} The divergence from TVSum (120.59) mathematically justifies the necessity of this benchmark for evaluating model robustness beyond the biases inherent in legacy visual-temporal priors.
\end{itemize}

\begin{table}[t]
\centering
\caption{\textbf{Effective dataset diversity.} The Vendi Score represents the effective number of unique, orthogonal concepts within each benchmark based on global embeddings. FVD is calculated relative to \mydata{}.}
\label{tab:app_diversity}
\resizebox{0.8\textwidth}{!}{%
\begin{tabular}{lccc}
\toprule
\textbf{Dataset} & \textbf{Vendi Score ($\uparrow$)} & \textbf{Cosine Similarity ($\downarrow$)} & \textbf{FVD}\\
\midrule
SumMe & 5.0 & 0.65 $\pm$ 0.07 & 186.44 \\
TVSum & 4.7 & 0.71 $\pm$ 0.10 & 120.59 \\ 
\rowcolor{highlight} \textbf{\mydata{} (Ours)} & \textbf{7.1} & \textbf{0.59 $\pm$ 0.10} & --- \\
\bottomrule
\end{tabular}
}
\end{table}

\subsection{Higher-Resolution Inter-Annotator Agreement Comparison}\label{sec:app_analysis}
\begin{figure}[t]
    \centering
    \includegraphics[width=1.0\linewidth]{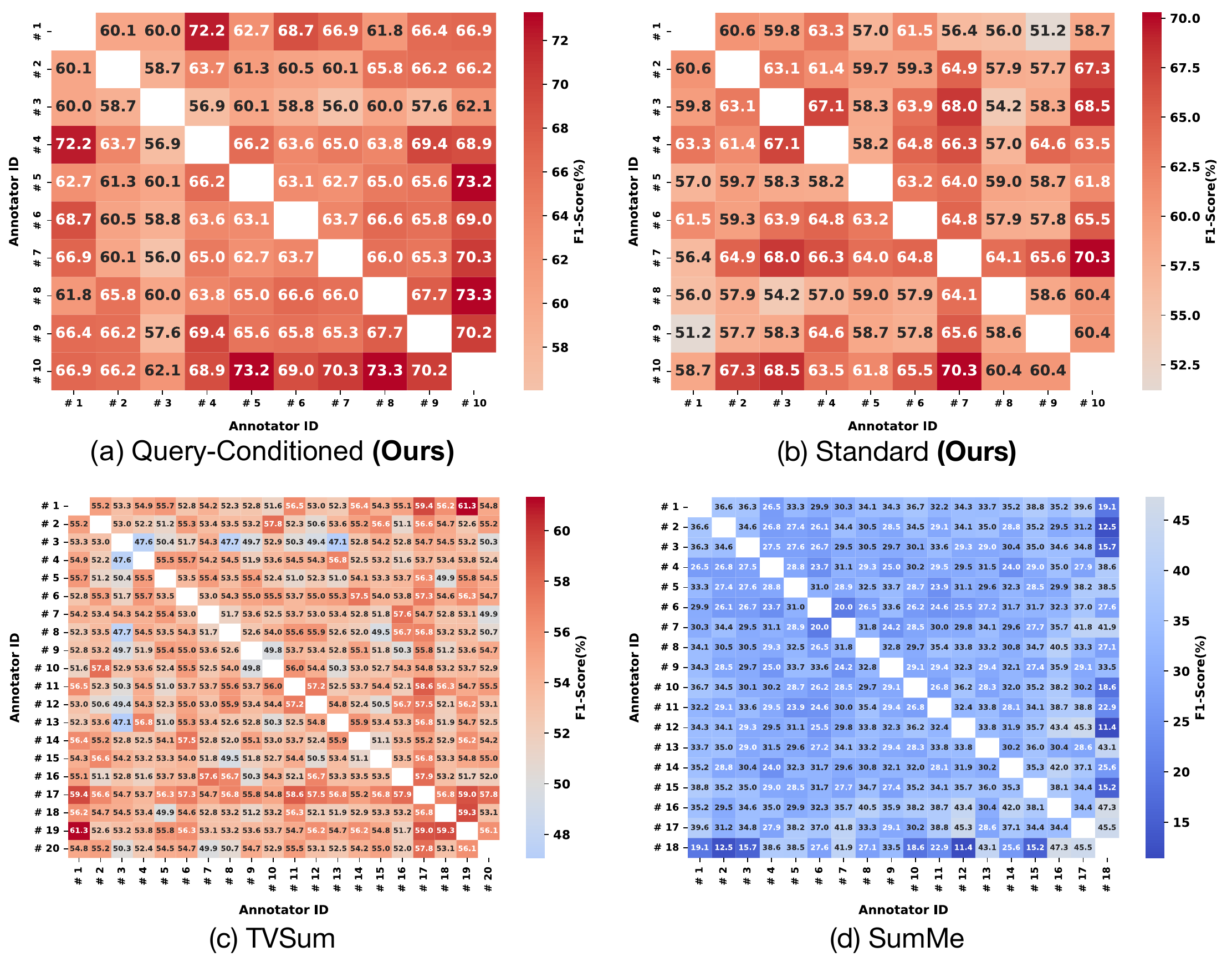}
     \caption{\textbf{Inter-annotator pair f1-score comparison.} A comparison of annotators agreement across 4 datasets. Our dataset ~\mydata{} exhibits a superior $F_1$ scores in Query-conditioned (a) and Standard (b) settings, \textbf{averaging above 60\%} relative to the TVSum (c) and SumMe (d) datasets, \textbf{averaging 53\% and 31\%} respectively, suggesting a higher quality annotations.}
     \label{fig:f1_heatmap_grid}
\end{figure}

\textbf{Higher-resolution analysis.} We present a pairwise inter-annotator $F_1$-score comparison in Figure \ref{fig:f1_heatmap_grid}. In both the query-conditioned and standard settings, our dataset exhibits superior $F_1$ scores, averaging 65\% and 61\% respectively (see Figures~\ref{fig:f1_heatmap_grid}(a) and (b)). These results represent a significant improvement in consensus compared to the well-established TVSum and SumMe datasets (see Figures~\ref{fig:f1_heatmap_grid}(c) and (d)).

\section{Additional details about our dataset}\label{sec:app_dataset_details}

\subsection{Descriptive Statistics}\label{sec:app_desc_stats}
\textbf{The statistical properties.} As summarized in Table~\ref{tab:linguistic_stats}, the statistical properties of ~\mydata{} highlight the distinct temporal and linguistic characteristics
of its reasoning categories. The \textbf{External Knowledge Reasoning (EKR)} category represents the most computationally demanding subset, featuring the longest average video duration ($252.3$s) and the highest mean frame count ($8,245$). In terms of linguistic structure, the \textbf{Temporal Reasoning (TR)} domain stands out with the longest average queries ($16.4$ words), as a result of the detailed chronological descriptors required to ground temporal requests. Conversely, the \textbf{High-Level Semantic (HLS)} domain exhibits a high Type-Token Ratio (TTR) of $0.604$ despite a relatively small vocabulary size of $58$. This suggests that while HLS queries are concise, they utilize a highly specific and diverse set of terms to convey nuanced narrative intent. Collectively, these metrics demonstrate that ~\mydata{} provides a balanced yet challenging benchmark, spanning a wide range of video lengths and query complexities.
\begin{table}[t]
\centering
\small
\caption{\textbf{Linguistic and temporal statistics of ~\mydata{}}. We report mean values for temporal metrics and linguistic diversity across Direct Visual (DV), Temporal Reasoning (TR), High-Level Semantic (HLS), and External Knowledge Reasoning (EKR) categories. The Type-Token Ratio (TTR) represents the mean lexical density per category.}
\label{tab:linguistic_stats}
\resizebox{0.9\textwidth}{!}{%
\begin{tabular}{l|ccc|ccc}
\toprule
\textbf{Category} & \textbf{Avg. \#frm}  & \textbf{FPS} & \textbf{Avg. Dur. (s)} & \textbf{Avg. Qry Len.} & \textbf{Vocab. Size} & \textbf{TTR ($\uparrow$)} \\
\midrule
DV  & 5,856 & 27.5 & 214.4 & 10.9 & 113 & 0.577 \\
TR  & 4,863 & 27.8 & 183.1 & 16.4 & 174 & 0.530 \\
HLS & 6,138 & 26.8 & 229.5 & 10.7 & 58  & 0.604 \\
EKR & 8,245 & 30.7 & 252.3 & 12.8 & 100 & 0.602 \\
\midrule
\textbf{Overall} & \textbf{6,083} & \textbf{28.2} & \textbf{214.4} & \textbf{13.1} & \textbf{353} & \textbf{0.578} \\
\bottomrule
\end{tabular}
}
\end{table}

\subsection{Additional Query Examples}\label{sec:app_more_query_exp}

\textbf{Cognitive demands across categories.}
The cognitive requirements of each category follow directly from the \textbf{query construction} and the specific video events they are designed to capture. The examples below illustrate the visual reasoning, temporal understanding, semantic interpretation, and external knowledge required by representative queries.

\textbf{Direct Visual Understanding (DV).}

\textbf{Query 1:} "Highlight segments where the wingsuit pilot navigates extremely close to terrain or other objects during flight."

\textbf{Requirement:} Requires continuous spatial and depth perception to assess proximity on a graded scale, distinguishing ordinary distant flight from increasingly close and high-risk interactions with surrounding terrain or objects.

\textbf{Query 2:} "Highlight scenes where only the shuttle's main engines are firing (visible fire is seen)."

\textbf{Requirement:} Requires fine-grained visual discrimination across the 1--5 relevance scale, separating initial ignition or smoke from scenes with clearly visible main-engine combustion.

\textbf{Temporal Reasoning (TR).}

\textbf{Query 1:} "Highlight the segments where the race winner takes the lead, and where he crosses the finish line till the 2nd place winner crosses it as well."

\textbf{Requirement:} Requires global temporal tracking across multiple events and subjects, including the buildup to the overtake, the lead transition, and the interval between the winner and second-place finisher crossing the finish line.

\textbf{Query 2:} "Focus on the scenes which directly lead to the referee making a call or signal."

\textbf{Requirement:} Requires causal temporal reasoning, linking the preceding foul or violation to the referee's subsequent decision and assigning relevance across the full causal sequence.

\textbf{High-Level Semantic Understanding (HLS).}

\textbf{Query 1:} "Highlight scenes where the protagonist expresses sadness, grief, or regret."

\textbf{Requirement:} Requires interpreting subtle affective and behavioral cues and mapping them onto an emotional-intensity scale, rather than relying only on explicit actions or objects.

\textbf{Query 2:} "Highlight scenes that show a clear emotional shift, such as a transition between different emotions."

\textbf{Requirement:} Requires tracking character-level emotional trajectories over time and identifying transitional moments where one emotional state develops into another.

\textbf{External Knowledge Reasoning (EKR).}

\textbf{Query 1:} "Highlight every scene where non-power (hand) tools are used."

\textbf{Requirement:} Requires external knowledge of tool categories to distinguish hand tools from powered tools and to score active use more highly than ambiguous or incidental appearances.

\textbf{Query 2:} "Highlight drinks with semi-iced or slushy consistency or texture; do not include fully liquid drinks."

\textbf{Requirement:} Requires domain knowledge of physical consistency and texture to distinguish fully liquid drinks from partially frozen, semi-iced, or slushy states along a graded relevance scale.

\subsection{Fragment-Level Variability}\label{sec:app_frag_std}

Following the methodology of~\citet{song2015tvsum,apostolidis2020performance}, we partition the videos into temporal segments using Kernel Temporal Segmentation (KTS)~\citep{potapov2014category}. These segments serve as the fundamental units from which the final summaries are constructed. Detailed implementation specifics are provided in Appendix Section~\ref{sec:app_eval_setup}.
In Figure~\ref{fig:fragment_std}, we analyze fragment-level score variability to assess consistency between annotators. As shown in Figure~\ref{fig:scene_stds_Query}, disagreement in query-focused summarization varies significantly across reasoning domains, differing from traditional importance-based benchmarks. High-Level Semantic (HLS) queries lead in mean disagreement, highlighting the subjective nature of interpreting intent or narrative. In contrast, the lower medians for Direct Visual (DV) and Temporal Reasoning (TR) tasks  point to a stronger consensus on physical and chronological cues. The wider variance in External Knowledge Reasoning (EKR)  further underscores how annotator background knowledge influences perceived fragment relevance.
\begin{figure}[t]
    \centering
    \begin{subfigure}{0.48\linewidth}
        \centering
        \includegraphics[width=\linewidth]{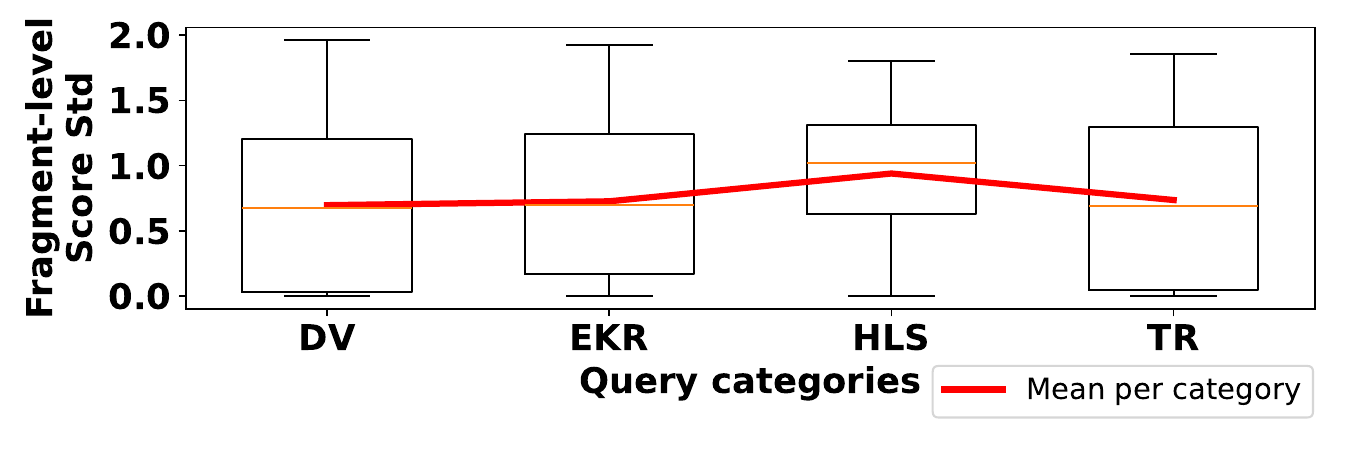}
        \caption{Query-conditioned annotations}
        \label{fig:scene_stds_Query}
    \end{subfigure}
    \hfill
    \begin{subfigure}{0.48\linewidth}
        \centering
        \includegraphics[width=\linewidth]{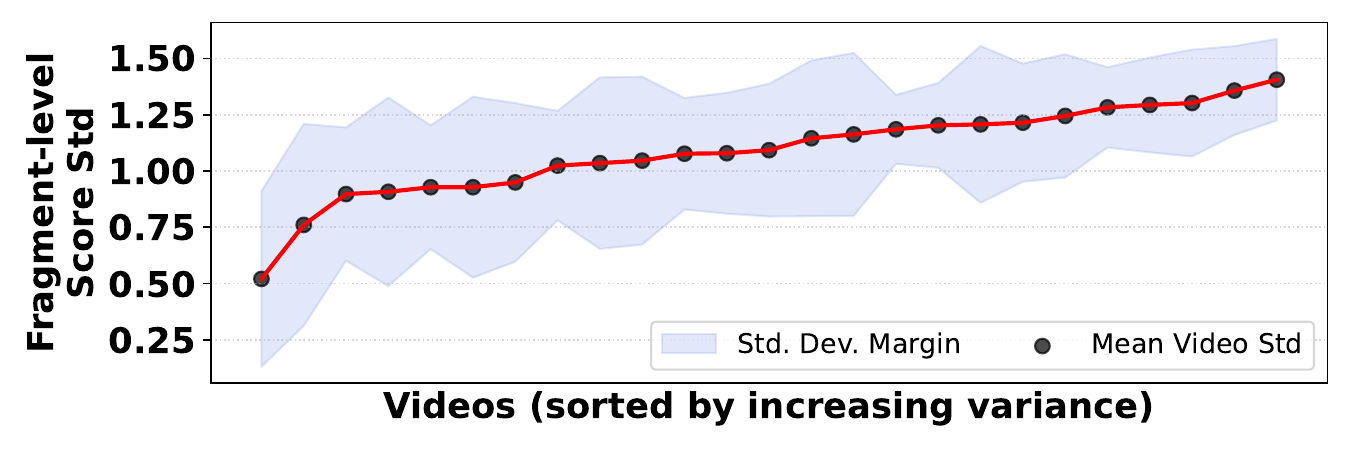}
        \caption{Standard annotations}
        \label{fig:scene_stds_standard}
    \end{subfigure}

    \caption{\textbf{Fragment-level variability}. We report fragment-level std. across annotations. (a) \textbf{Query-conditioned annotations}: High level semantics (HLS) queries exhibit the highest subjectivity, while Direct visual (DV) and Temporal Reasoning (TR) show greater consensus. (b) \textbf{Standard annotations}: videos sorted by increasing variance; the red line tracks the mean fragment-level std.}
    \label{fig:fragment_std}
\end{figure}
In addition, Figure~\ref{fig:scene_stds_standard} illustrates fragment-level variability between user annotations for the standard summary task—focusing on the main events, actions and core messages. On average, the fragment-level std. is $\approx$ 0.9 with a 0.2 margin. These values remain relatively low considering the 1–5 scoring scale, suggesting that despite the inherent subjectivity of summarization, there is a consistent underlying consensus among annotators.

\subsection{Additional Annotation Details}\label{sec:app_Additional Annotation Details}

\textbf{Preprocessing.}
All videos were annotated without audio, ensuring that annotation decisions relied exclusively on visual information. During the pilot annotation phase, we observed that introductory and concluding segments (e.g., title screens and credits) exhibited high variability in importance scores across annotators. Because these segments were typically weakly related to the core video content and introduced unnecessary annotation noise, they were systematically trimmed from all videos prior to annotation.

Additionally, a subset of videos containing relatively static content was temporally downsampled (e.g., $\times 2$ playback speed). In these videos, individual events extended over substantially longer durations than average, resulting in considerable temporal redundancy. Increasing the temporal density of these low-paced segments reduced redundancy while preserving their semantic content. Crucially, temporally downsampled videos were never paired with Temporal Reasoning (TR) queries, thereby preserving the original motion dynamics and duration cues for queries requiring complex temporal dependencies.

\textbf{Annotator training.}
A cohort of 10 annotators participated in the study, with all annotators completing an interactive, in-person, multi-stage training program before beginning annotation. Training first introduced the broader video summarization task, annotation objectives, evaluation protocol, and detailed annotation guidelines. Annotators then completed practice video sets spanning the same domains, query types, and core event themes represented in ~\mydata{}. Through discussions with peer annotators and instructors, they were calibrated on fine-grained temporal scoring and, in particular, on distinguishing core events, indirectly query-relevant events, contextual or narrative buildup, and irrelevant or filler content.

A central component of training was emphasizing that annotation is a \emph{fine-grained, non-binary} scoring task rather than binary highlight detection. Annotators were explicitly trained to distinguish core events, which should generally receive the highest scores, from relevant contextual buildup or transitions, which may receive intermediate scores, and filler content, which should receive low scores. Pilot examples were used to calibrate this interpretation and reduce inter-annotator variability before the main annotation phase.

\textbf{Annotation protocol and task guidelines.}
Annotators were instructed to watch each video in its entirety from start to finish before assigning scores, with explicit emphasis on annotation quality rather than annotation speed. We considered two annotation settings:

\textbf{(A) Standard Video Summarization.}
Annotators rated the overall importance of each video segment using a five-point importance scale:
$1$ = not important at all,
$2$ = slightly important,
$3$ = moderately important,
$4$ = important, and
$5$ = very important.
Annotators were instructed to consider whether a segment contained an important action or event, contributed meaningfully to the main narrative, or provided essential context for understanding subsequent events.

\textbf{(B) Query-Conditioned Video Summarization.}
Annotators rated each segment strictly according to its relevance to the specified query, independently of its general importance to the overall video. We used a five-point relevance scale:
$1$ = not relevant at all,
$2$ = slightly relevant,
$3$ = moderately relevant,
$4$ = relevant, and
$5$ = very relevant.
This distinction ensured that segments important to the video's general narrative were not automatically assigned high scores when they were unrelated to the query.

\textbf{Explicit annotation constraints.}
Annotators were required to understand and verify any definitions, rules, or domain-specific context implied by a query before assigning scores. For both standard and query-conditioned annotation, instructors repeatedly emphasized non-binary scoring and temporal context. In particular, segments surrounding a core event could receive meaningful intermediate scores when they provided necessary buildup, transitions, or contextual information, even when they did not contain the focal event itself. Conversely, high scores were reserved for segments containing the central event or information directly relevant to the annotation objective.

\textbf{Quality control and re-annotation.}
Confirmed annotation issues triggered re-annotation. Annotations with an $F_1$ score below 50\% against any validator's summary were flagged for manual review. All query-conditioned annotations satisfied our quality-control criteria during the initial validation pass and therefore required no re-annotation. For standard video summarization, fewer than $2\%$ of annotations were rejected during quality control: 15 out of 850 individual annotations, spanning four videos and four annotators.  Rejected annotations primarily exhibited one of two issues: (i) failure to capture the complete temporal extent of a core event together with its relevant contextual buildup, or (ii) inconsistent, isolated scoring patterns resulting from a misunderstanding of the fine-grained annotation protocol. These annotations underwent a targeted second-round annotation procedure. 

\textbf{Independent human validation.} Three independent human validators assessed all video--query pairs.
They watched the videos without audio, verified that each query could
be answered from identifiable visual events, and assessed its reasoning
and knowledge requirements. Blinded to the original annotations and
summaries, each validator directly selected query-relevant intervals
under the same 15\% duration budget, with interval boundaries chosen
independently of the predefined scenes. We compared each validator's
binary summary with all ten annotation-derived summaries using
temporal-overlap $F_1$. Mean pairwise $F_1$ among validators was 69.54\%.
Mean $F_1$ against the annotation-derived summaries was 65.94\% for DV,
79.02\% for TR, 60.16\% for HLS, and 60.83\% for EKR.

\subsection{Evaluation Setup}\label{sec:app_eval_setup}

\textbf{Fragment segmentation.}
Rather than adopting the rigid constraints of uniform segmentation~\citep{zhao2014quasi}, our framework leverages Kernel Temporal Segmentation (KTS)~\citep{potapov2014category} to partition videos into semantically grounded fragments. We formalize the segmentation process as a change-point detection task~\citep{potapov2014category}, a statistically principled method for capturing temporal shifts in the data distribution~\citep{basseville1993detection}. This approach ensures that the resulting shots are visually consistent, providing a stable basis for evaluating complex temporal dependencies and external knowledge integration.

\textbf{Fragment-based scoring.}
Initially, shot-level scores (each 2 consecutive non-overlapping seconds) are projected into frame-level importance scores, and the importance score of each fragment is then computed as the mean of the frame-level scores within its temporal boundaries.

\textbf{Summary generation.}
Following prior work~\citep{song2015tvsum,apostolidis2020performance}, and given  fragment-level importance scores, we generate a summary by solving a 0/1 knapsack problem to maximize the captured importance within a fixed time budget: $$
\max_{u} \sum_{i=1}^{N} u_i v_i \;\; \text{subject to} \;\; \sum_{i=1}^{N} u_i w_i \leq L, \; u_i \in \{0,1\}.$$

where $v_i$ and $w_i$ denote the importance score and duration of fragment $i$, respectively, and $u_i$ is a binary indicator of whether fragment $i$ is included in the summary, and $N$ is the total number of fragments, respectively. The final summary is constructed by concatenating selected fragments in chronological order, and the summary budget $L$ is set to 15\% of the original video duration. 

\textbf{PoR variants.} PoR (Frame) samples a random importance score for each frame and averages the scores within each candidate fragment. PoR-2s samples one random score per fixed 2-second segment, and PoR-KTS samples one per KTS shot. All three construct summaries using knapsack under the same 15\% duration budget.

\textbf{Relevance concentration within the summary budget.} For each video--query pair, we averaged the ten annotators' relevance
scores within each KTS scene and identified scenes with a mean score
of at least 4.5. The combined duration of these scenes accounted for
$5.6\% \pm 7.3\%$ of the video duration. All highly rated scenes
collectively fit within the 15\% summary budget in approximately 90\%
of video--query pairs, with category-level rates ranging from 80\%
to 95\%.  Thus, the budget generally accommodates the most relevant events without substantial selection trade-offs.

\textbf{Evaluation metrics and protocol.} 
Following the established evaluation protocol in~\citep{apostolidis2020performance}, we generated five randomly-generated, non-overlapping train/test splits with a ratio of 80/20. We report the average performance metrics across these five splits for all evaluated models. We assess the quality of the automatically generated summary $\mathcal{S}$ by measuring the average agreement between it and every single gold standard $\mathcal{GT}_i \in \mathcal{GT}$ using the \textbf{F1-score}. Temporal-overlap F1 measures agreement between
selected intervals and reference summaries.
However, evaluating redundancy, event coverage,
and narrative continuity requires additional metrics.

\textbf{Aggregation and confidence intervals.}
$F_1$ is computed per query and averaged within each of the five splits (12 test queries per split).
We report the mean of the five split means, which equals the mean over all 60 queries because the splits partition the queries.
95\% confidence intervals are Student-$t$ intervals over the five split means,
$\bar{x} \pm t_{0.975,4}\, s/\sqrt{5}$ with $t_{0.975,4}=2.776$,
where $s$ is the sample standard deviation of the split means.

\subsection{Results Reproducibility}\label{sec:appp_results_reproducibility}

All experiments are fully reproducible using the provided dataset and publicly available implementations of baseline methods. For all standard (non query-conditioned) settings, we directly used the official codebases and followed their original training and evaluation protocols without modification, ensuring faithful reproduction of reported results.
For query-conditioned settings, we adapted LGRLN~\citep{li2025language} and Prompts2Summs (P2S)~\citep{barbara2025prompts} to our benchmark while preserving their original architectures and optimization procedures. The adaptations were limited to ensuring compatibility with the ~\mydata{} evaluation setting and did not modify the underlying learning objectives or model design.
For FCSNA~\citep{patel2024interestsummariesqueryfocusedlong}, we used the publicly available implementation based on the CHAN architecture originally proposed for the QFVS ~\citep{sharghi2017query} dataset, and adapted it to support our dataset format and evaluation pipeline. 

We ran the authors' official QD-DETR~\citep{moon2023query} code without changing any source file, adding only our dataset wrapper that feeds it CLIP ViT-B/32 features of 2\,s clips, CLIP text-token features, and the 10 annotators' scores as saliency labels through the code's saliency-only (TVSum) branch: the zero-shot row uses the authors' released CLIP-only QVHighlights~\citep{lei2021detecting} checkpoint, and the supervised row is trained from scratch on the 48 training queries of each split with the authors' TVSum recipe (batch size 4, learning rate $10^{-3}$, 2000 epochs). UniVTG~\citep{lin2023univtg} was run the same way (using official code), unmodified, same features, splits and evaluation, with the zero-shot row using the released CLIP-B/32 checkpoint pretrained on 4M samples without downstream fine-tuning and the supervised row trained from scratch with the TVSum recipe of the paper's appendix (batch size 4, 200 epochs, AdamW with learning rate $10^{-4}$, hidden size 512 to match the released checkpoint), scoring clips with the foreground head as in the paper; both models are evaluated at the last epoch with the benchmark's 15\% knapsack F1, with no epoch selection on test data.

\section{Additional results, Statistical analysis, and robustness}\label{sec:app_state_rob}

\subsection{Additional Results for query-conditioned Summarization}\label{app:query-summarization-results}

\textbf{Temporal reasoning remains the primary bottleneck.}
Table~\ref{tab:category_results_app} shows that Temporal Reasoning
(TR) has the lowest $F_1$ in 16 of 24 configurations, followed by
External Knowledge Reasoning (EKR) in seven. Across scene-level and
full-video MLLMs with 2-second scoring, TR scores range from
$47.50\%$ to $51.54\%$, compared with $50.20\%$ to $59.98\%$ for
Direct Visual (DV) and $51.62\%$ to $61.16\%$ for High-Level
Semantics (HLS). With KTS scoring, TR scores range from $45.62\%$
to $53.05\%$.

Frame-level PoR reaches $47.10\%$ on TR, and the human reference
(PoH) reaches $63.80\%$. The strongest TR result, Gemini 3.1 Pro
with full-video input and KTS scoring, reaches $53.05\%$, leaving
a gap of 10.75 percentage points to PoH. The corresponding gap on
HLS is 4.15 points, between the highest model score of $61.25\%$
and the human reference of $65.40\%$.

\textbf{Effects of input context and scoring granularity.}
TR has the lowest $F_1$ in four of the six full-video configurations
and scores below HLS in all six. For InternVL3-8B, switching from
scene-level to full-video input changes TR $F_1$ from $48.61\%$ to
$48.51\%$ with 2-second scoring and from $46.52\%$ to $45.62\%$
with KTS scoring. Holding the model and input setting fixed, the
change in TR $F_1$ from 2-second to KTS scoring ranges from
$-2.89$ to $+2.96$ points across configurations. For Qwen3-VL-8B and InternVL3-8B, full-video input yielded lower overall $F_1$ in three of four matched comparisons and a 0.01-percentage-point increase in the fourth (see Table~\ref{tab:category_results_app}).

\textbf{Rank correlations by reasoning category.}
Table~\ref{tab:query-category-rank} shows that Temporal Reasoning (TR) has the unique lowest correlation on both
metrics in 10 of 23 configurations, followed by External Knowledge
Reasoning (EKR) in 7 of 23. For Gemini 3.1 Pro with full-video input,
EKR has the lowest correlation on both metrics with 2-second scoring
($\rho=0.041$, $\tau=0.039$) and KTS scoring
($\rho=0.053$, $\tau=0.051$).

\textbf{Comparison with the PoR baseline.}
Table~\ref{tab:paired_significance} reports two-sided paired Wilcoxon
signed-rank tests against frame-level PoR across 60 video--query pairs.
At the nominal $0.05$ threshold, six MLLM configurations have higher
mean $F_1$ than PoR and unadjusted $p$-values below $0.05$.
These include scene-level GPT-5.6 Luna with 2-second scoring
($p=1.8\times10^{-5}$) and KTS scoring ($p=0.0445$), scene-level
InternVL3-8B with 2-second scoring ($p=0.0007$), full-video Gemini 3.1
Pro with 2-second scoring ($p=0.0029$) and KTS scoring ($p=0.0006$),
and full-video Qwen3-VL-8B with KTS scoring ($p=0.0414$).
FCSNA ($p=0.0034$) and PoH ($p=5.0\times10^{-10}$) also have higher
mean $F_1$ and $p$-values below this threshold. PoR-2s
($p=2.6\times10^{-5}$), PoR-KTS ($p=5.1\times10^{-11}$), and zero-shot
UniVTG ($p=0.0151$) have lower mean $F_1$ and $p$-values below $0.05$.
The reported $p$-values for LGRLN and all tested P2S variants exceed
$0.05$.

\begin{table}[t]
\centering
\caption{\textbf{Benchmarking query-conditioned video summarization methods.} We report F1 scores (mean $\pm$ standard deviation, \%) across query categories and overall. Underlined values indicate the lowest-performing category for each method; the final row counts the lowest-performing category
across 24 configurations, including CLIP and excluding
PoR variants, PoH, RS, US, CK, and GPT-4o.}
\label{tab:category_results_app}

\resizebox{\textwidth}{!}{%
\begin{tabular}{l|ccccc|c}
\toprule
\textbf{Model} & \textbf{DV} & \textbf{TR} & \textbf{HLS}
& \textbf{EKR} & \textbf{Avg.} & \textbf{Lowest} \\
\midrule

\multicolumn{7}{l}{\textbf{Baselines}} \\
PoR (Frame)
& $50.25 \pm 13.29$ & $\underline{47.10} \pm 13.01$
& $54.91 \pm 11.57$ & $49.25 \pm 14.45$ & $\mathbf{49.90 \pm 13.13}$ & TR \\
PoR-2s
& $48.59 \pm 12.07$ & $\underline{45.58} \pm 12.28$
& $53.28 \pm 10.40$ & $47.67 \pm 12.34$ & $\mathbf{48.09 \pm 11.94}$ & TR \\
PoR-KTS
& $43.85 \pm 11.13$ & $\underline{41.95} \pm 10.08$
& $49.16 \pm 7.97$ & $42.37 \pm 8.84$ & $\mathbf{43.69 \pm 9.95}$ & TR \\
PoH
& $\underline{63.60} \pm 12.10$ & $63.80 \pm 11.85$
& $65.40 \pm 10.40$ & $65.50 \pm 11.20$ & $\mathbf{64.60 \pm 11.39}$ & DV \\
RS
& $23.1 \pm 15.40$ & $\underline{22.6} \pm 14.80$
& $22.7 \pm 13.90$ & $24.4 \pm 15.10$ & $\mathbf{23.2 \pm 14.80}$ & TR \\
US
& $14.1 \pm 12.30$ & $\underline{11.0} \pm 11.10$
& $14.5 \pm 10.80$ & $18.5 \pm 13.20$ & $\mathbf{14.08 \pm 11.92}$ & TR \\
CK
& $\underline{13.0} \pm 10.50$ & $14.4 \pm 11.20$
& $15.9 \pm 9.80$ & $21.0 \pm 12.40$ & $\mathbf{15.64 \pm 11.2}$ & DV \\
CLIP
& $28.4 \pm 16.10$ & $30.3 \pm 15.90$
& $31.7 \pm 14.20$ & $\underline{26.6} \pm 15.80$ & $\mathbf{29.2 \pm 15.50}$ & EKR \\
\midrule
\midrule
\multicolumn{7}{l}{\textbf{SOTA query-conditioned methods}} \\
LGRLN
& $47.36 \pm 19.30$ & $\underline{43.57} \pm 15.94$
& $51.01 \pm 14.14$ & $51.68 \pm 14.21$ & $\mathbf{47.58 \pm 16.23}$ & TR \\
FCSNA
& $56.24 \pm 17.10$ & $\underline{50.43} \pm 13.21$
& $59.11 \pm 11.01$ & $50.62 \pm 13.28$ & $\mathbf{53.52 \pm 14.27}$ & TR \\

QD-DETR (zero-shot)
& $47.77 \pm 17.60$ & $\underline{46.89} \pm 18.17$
& $52.44 \pm 18.17$ & $47.62 \pm 15.96$ & $\mathbf{48.15 \pm 17.19}$ & TR \\
QD-DETR (supervised)
& $55.37 \pm 16.61$ & $52.29 \pm 16.89$
& $53.26 \pm 18.95$ & $\underline{51.65} \pm 15.88$ & $\mathbf{53.22 \pm 16.54}$ & EKR \\
UniVTG (zero-shot)
& $43.36 \pm 21.73$ & $\underline{41.76} \pm 17.18$
& $48.57 \pm 25.25$ & $52.50 \pm 19.74$ & $\mathbf{45.59 \pm 20.38}$ & TR \\
UniVTG (supervised)
& $49.17 \pm 15.81$ & $\underline{47.88} \pm 15.56$
& $55.82 \pm 7.97$ & $50.41 \pm 15.00$ & $\mathbf{50.01 \pm 14.54}$ & TR \\

\midrule
\multicolumn{7}{l}{\textbf{P2S (LLM)}} \\

GPT-5.6-Sol
& $55.47 \pm 15.80$ & $\underline{49.00} \pm 13.50$
& $58.98 \pm 11.20$ & $53.80 \pm 14.10$ & $\mathbf{53.48 \pm 14.17}$ & TR \\
GPT-4o
& $50.06 \pm 15.02$ & $\underline{45.62} \pm 17.47$
& $56.04 \pm 14.71$ & $53.69 \pm 15.64$ & $\mathbf{50.27 \pm 16.04}$ & TR \\

Gemini-3.6-Flash
& $52.30 \pm 14.21$ & $\underline{44.51} \pm 15.70$
& $56.82 \pm 10.15$ & $49.91 \pm 13.43$ & $\mathbf{49.86 \pm 14.39}$ & TR \\
Claude-Fable-5
& $52.22 \pm 14.55$ & $\underline{46.24} \pm 17.63$
& $58.93 \pm 13.32$ & $50.89 \pm 9.53$ & $\mathbf{50.94 \pm 14.88}$ & TR \\
Qwen3.6 27B
& $50.34 \pm 12.98$ & $50.50 \pm 17.78$
& $52.41 \pm 12.02$ & $\underline{47.20} \pm 13.21$ & $\mathbf{50.02 \pm 14.36}$ & EKR \\
Qwen3-VL 8B
& $50.53 \pm 11.16$ & $47.28 \pm 14.40$
& $56.40 \pm 9.06$ & $\underline{47.05} \pm 14.97$ & $\mathbf{49.57 \pm 13.04}$ & EKR \\

\midrule
\multicolumn{7}{l}{\textbf{Scene-level MLLM -- 2s scoring}} \\
Qwen3-VL-8B
& $59.08 \pm 17.69$ & $47.50 \pm 20.03$
& $59.07 \pm 14.92$ & $\underline{44.26} \pm 13.69$ & $\mathbf{52.01 \pm 18.18}$ & EKR \\
InternVL3-8B
& $59.49 \pm 19.01$ & $\underline{48.61} \pm 15.95$
& $61.16 \pm 13.91$ & $57.93 \pm 13.05$ & $\mathbf{55.78 \pm 16.55}$ & TR \\
GPT 5.6 Luna
& $59.98 \pm 16.11$ & $\underline{50.98} \pm 17.38$
& $59.88 \pm 14.84$ & $54.36 \pm 16.34$ & $\mathbf{55.75 \pm 16.50}$ & TR \\

\midrule
\multicolumn{7}{l}{\textbf{Scene-level MLLM -- KTS scoring}} \\
Qwen3-VL-8B
& $52.84 \pm 18.66$ & $50.46 \pm 19.94$
& $61.14 \pm 14.78$ & $\underline{47.13} \pm 15.53$ & $\mathbf{52.06 \pm 17.82}$ & EKR \\
InternVL3-8B
& $57.52 \pm 18.59$ & $\underline{46.52} \pm 14.90$
& $58.36 \pm 16.98$ & $55.72 \pm 17.85$ & $\mathbf{53.59 \pm 17.35}$ & TR \\
GPT 5.6 Luna
& $56.08 \pm 14.63$ & $\underline{48.90} \pm 13.59$
& $61.25 \pm 11.50$ & $51.06 \pm 14.88$ & $\mathbf{53.37 \pm 14.28}$ & TR \\

\midrule
\midrule
\multicolumn{7}{l}{\textbf{Full-video MLLM -- 2s scoring}} \\
Gemini 3.1 Pro
& $54.47 \pm 19.11$ & $\underline{51.54} \pm 15.57$
& $57.90 \pm 19.64$ & $57.53 \pm 17.39$ & $\mathbf{54.67 \pm 17.43}$ & TR \\
Qwen3-VL-8B
& $52.24 \pm 17.50$ & $\underline{47.94} \pm 15.35$
& $57.31 \pm 18.81$ & $48.92 \pm 13.05$ & $\mathbf{50.85 \pm 16.04}$ & TR \\
InternVL3-8B
& $50.20 \pm 14.53$ & $\underline{48.51} \pm 14.34$
& $51.62 \pm 20.89$ & $51.95 \pm 20.34$ & $\mathbf{50.23 \pm 16.50}$ & TR \\

\midrule
\multicolumn{7}{l}{\textbf{Full-video MLLM -- KTS scoring}} \\
Gemini 3.1 Pro
& $55.14 \pm 19.25$ & $\underline{53.05} \pm 18.15$
& $55.89 \pm 20.12$ & $57.17 \pm 17.76$ & $\mathbf{54.99 \pm 18.28}$ & TR \\
Qwen3-VL-8B
& $52.59 \pm 13.68$ & $49.95 \pm 18.58$
& $60.23 \pm 15.02$ & $\underline{48.92} \pm 20.08$ & $\mathbf{52.06 \pm 17.08}$ & EKR \\
InternVL3-8B
& $\underline{42.91} \pm 19.68$ & $45.62 \pm 16.99$
& $60.19 \pm 14.30$ & $53.80 \pm 21.40$ & $\mathbf{48.76 \pm 19.10}$ & DV \\

\midrule
\textbf{Lowest $F_1$ frequency}
& \textbf{1/24 (4.2\%)}
& \textbf{16/24 (66.7\%)}
& \textbf{0/24 (0.0\%)}
& \textbf{7/24 (29.2\%)}
& -- & -- \\
\bottomrule
\end{tabular}%
}

\end{table}

\begin{table}[t]
\centering
\caption{\textbf{Rank correlations for query-conditioned video summarization.}
We report Spearman's $\rho$ and Kendall's $\tau$ by query category and
overall. Each cell lists $\rho/\tau$. PoH gives pairwise human agreement. The final row counts a category only if it is the unique minimum on both
metrics at the reported precision. The denominator includes all 23 model
configurations and excludes the PoR variants and PoH. One configuration
has a tie for the lowest $\rho$ and contributes only to the denominator.}
\label{tab:query-category-rank}

\resizebox{\linewidth}{!}{%
\begin{tabular}{l|cccc|c}
\toprule
\textbf{Method}
& \shortstack{\textbf{DV}\\$\rho/\tau$}
& \shortstack{\textbf{TR}\\$\rho/\tau$}
& \shortstack{\textbf{HLS}\\$\rho/\tau$}
& \shortstack{\textbf{EKR}\\$\rho/\tau$}
& \shortstack{\textbf{Avg.}\\$\rho/\tau$} \\
\midrule

\multicolumn{6}{l}{\textbf{Baselines}} \\
PoR (Frame)
& $-0.014/-0.011$ & $0.003/0.002$ & $0.007/0.006$
& $-0.016/-0.012$ & $-0.006/-0.004$ \\
PoR-2s
& $0.002/0.002$ & $0.002/0.001$ & $0.003/0.002$
& $0.005/0.004$ & $0.003/0.002$ \\
PoR-KTS
& $-0.003/-0.003$ & $-0.002/-0.002$ & $-0.001/-0.001$
& $-0.009/-0.007$ & $-0.004/-0.003$ \\
PoH (human, pairwise)
& $0.647/0.607$ & $0.568/0.543$ & $0.509/0.461$
& $0.592/0.559$ & $0.588/0.554$ \\

\midrule
\midrule
\multicolumn{6}{l}{\textbf{SOTA query-conditioned methods}} \\
LGRLN
& $-0.090/-0.072$ & $-0.003/-0.002$ & $-0.122/-0.094$
& $-0.003/-0.003$ & $-0.047/-0.037$ \\
FCSNA
& $0.027/0.022$ & $-0.001/0.000$ & $0.026/0.022$
& $-0.015/-0.012$ & $0.009/0.007$ \\

QD-DETR (zero-shot)
& $0.023/0.020$ & $0.203/0.161$ & $0.153/0.119$
& $0.136/0.108$ & $0.127/0.101$ \\
QD-DETR (supervised)
& $0.173/0.163$ & $0.091/0.085$ & $0.061/0.057$
& $0.052/0.051$ & $0.096/0.090$ \\
UniVTG (zero-shot)
& $0.022/0.016$ & $0.000/0.000$ & $0.036/0.030$
& $0.040/0.030$ & $0.021/0.016$ \\
UniVTG (supervised)
& $0.079/0.066$ & $0.122/0.098$ & $0.104/0.080$
& $0.023/0.020$ & $0.085/0.070$ \\

\midrule
\multicolumn{6}{l}{\textbf{P2S (LLM)}} \\
GPT-5.6-Sol
& $0.054/0.042$ & $0.019/0.015$ & $0.029/0.023$
& $0.062/0.049$ & $0.040/0.031$ \\
Claude-Fable-5
& $0.064/0.050$ & $0.022/0.017$ & $0.044/0.033$
& $0.077/0.061$ & $0.050/0.039$ \\
Qwen3.6 27B
& $0.004/0.003$ & $0.044/0.035$ & $-0.009/-0.007$
& $0.038/0.029$ & $0.023/0.018$ \\
Gemini-3.6-Flash & $0.062/0.049$ & $0.017/0.013$ & $0.029/0.023$ & $0.048/0.038$ & $0.039/0.031$ \\
Qwen3-VL-8B (P2S) & $-0.001/0.000$ & $0.020/0.017$ & $-0.003/-0.002$ & $0.035/0.028$ & $0.014/0.012$ \\

\midrule
\multicolumn{6}{l}{\textbf{Scene-level MLLM -- 2s scoring}} \\
Qwen3-VL-8B
& $0.459/0.419$ & $0.186/0.172$ & $0.333/0.299$
& $0.225/0.202$ & $0.298/0.272$ \\
InternVL3-8B
& $0.402/0.370$ & $0.128/0.115$ & $0.370/0.339$
& $0.199/0.181$ & $0.263/0.240$ \\
GPT 5.6 Luna
& $0.471/0.425$ & $0.244/0.226$ & $0.359/0.319$
& $0.244/0.220$ & $0.327/0.296$ \\

\midrule
\multicolumn{6}{l}{\textbf{Scene-level MLLM -- KTS scoring}} \\
Qwen3-VL-8B
& $0.470/0.425$ & $0.210/0.196$ & $0.359/0.322$
& $0.198/0.181$ & $0.311/0.283$ \\
InternVL3-8B
& $0.452/0.417$ & $0.122/0.115$ & $0.318/0.290$
& $0.182/0.170$ & $0.268/0.247$ \\
GPT 5.6 Luna
& $0.463/0.419$ & $0.252/0.233$ & $0.392/0.350$
& $0.291/0.265$ & $0.344/0.312$ \\

\midrule
\midrule
\multicolumn{6}{l}{\textbf{Full-video MLLM -- 2s scoring}} \\
Gemini 3.1 Pro
& $0.099/0.096$ & $0.103/0.099$ & $0.167/0.156$
& $0.041/0.039$ & $0.100/0.095$ \\
Qwen3-VL-8B
& $0.139/0.126$ & $0.069/0.063$ & $0.125/0.112$
& $0.153/0.140$ & $0.116/0.106$ \\
InternVL3-8B
& $-0.008/-0.009$ & $0.113/0.107$ & $-0.058/-0.056$
& $0.032/0.028$ & $0.036/0.033$ \\

\midrule
\multicolumn{6}{l}{\textbf{Full-video MLLM -- KTS scoring}} \\
Gemini 3.1 Pro
& $0.134/0.129$ & $0.159/0.153$ & $0.132/0.122$
& $0.053/0.051$ & $0.127/0.121$ \\
Qwen3-VL-8B
& $0.324/0.295$ & $0.034/0.032$ & $0.302/0.275$
& $0.157/0.141$ & $0.181/0.165$ \\
InternVL3-8B
& $0.158/0.147$ & $0.097/0.091$ & $0.139/0.123$
& $0.016/0.016$ & $0.105/0.097$ \\

\midrule
\textbf{Lowest category frequency}
& 1/23 (4.3\%)
& \textbf{10/23 (43.5\%)}
& 4/23 (17.4\%)
& 7/23 (30.4\%)
& --- \\
\bottomrule
\end{tabular}%
}

\end{table}

\begin{table}[t]
\centering
\caption{\textbf{Paired significance tests against frame-level PoR.}
We apply two-sided Wilcoxon signed-rank tests to paired $F_1$ scores
for 60 video--query pairs. For each pair, the PoR reference is the
mean $F_1$ over 100 random seeds. Its overall mean is 49.68\%.
$\bar{F}_1$ denotes the mean of the per-query scores used in the test.
A downward arrow marks a mean below PoR. We report unadjusted
$p$-values.}
\label{tab:paired_significance}
\resizebox{1.0\textwidth}{!}{%
\begin{tabular}{l|l|c|c}
\toprule
\textbf{Model} & \textbf{Category} & $\bar F_1$ & \textbf{Paired $p$-value (vs.\ PoR)} \\
\midrule
PoR-KTS                       & Random variant                  & 43.69 & $5.1\times10^{-11}$\,$\downarrow$ \\
PoH (human upper bound)       & Human ceiling                   & 64.48 & $5.0\times10^{-10}$ \\
GPT-5.6 Luna (2s)             & MLLM (per-scene)                & 55.75 & $1.8\times10^{-5}$ \\
PoR-2s                        & Random variant                  & 48.09 & $2.6\times10^{-5}$\,$\downarrow$ \\
Gemini 3.1 Pro (KTS)          & MLLM (whole-video)              & 54.99 & $0.0006$ \\
InternVL3-8B (2s)             & MLLM (per-scene)                & 55.78 & $0.0007$ \\ 
Gemini 3.1 Pro (2s)           & MLLM (whole-video)              & 54.67 & $0.0029$ \\
FCSNA-QFVS                    & Supervised                      & 53.52 & $0.0034$ \\
UniVTG (zero-shot)            & Query-conditioned (zero-shot)   & 45.59 & $0.0151$\,$\downarrow$ \\
Qwen3-VL-8B (KTS, full video) & MLLM (whole-video)              & 52.06 & $0.0414$ \\
GPT-5.6 Luna (KTS)            & MLLM (per-scene)                & 53.37 & $0.0445$ \\
QD-DETR (supervised)          & Supervised                      & 53.22 & $0.0575$ \\
InternVL3-8B (KTS)            & MLLM (per-scene)                & 53.59 & $0.0962$ \\
LGRLN                         & Supervised                      & 47.58 & $0.1951$\,$\downarrow$ \\
Qwen3-VL-8B (KTS)             & MLLM (per-scene)                & 52.06 & $0.2108$ \\
Qwen3-VL-8B (2s)              & MLLM (per-scene)                & 52.01 & $0.299$ \\
Claude-fable-5                & Text-LLM (P2S)                  & 50.94 & $0.3027$ \\
QD-DETR (zero-shot)           & Query-conditioned (zero-shot)   & 48.15 & $0.4138$\,$\downarrow$ \\
InternVL3-8B (2s, full video) & MLLM (whole-video)              & 50.23 & $0.5363$ \\
Qwen3-VL-8B (2s, full video)  & MLLM (whole-video)              & 50.85 & $0.664$ \\
InternVL3-8B (KTS, full video)& MLLM (whole-video)              & 48.76 & $0.691$\,$\downarrow$ \\
Qwen3-VL-8B (P2S)             & Text-LLM (P2S)                  & 49.57 & $0.7628$\,$\downarrow$ \\
Qwen3.6-27B                   & Text-LLM (P2S)                  & 50.02 & $0.7797$ \\
UniVTG (supervised)           & Supervised                      & 50.01 & $0.8946$ \\
Gemini-3.6-flash              & Text-LLM (P2S)                  & 49.86 & $0.9238$ \\
GPT-4o                 & Text-LLM (P2S)                  & 50.27 & $0.9824$ \\
\bottomrule
\end{tabular}
}
\end{table}

\subsection{Additional Results for Standard Summarization}\label{app:standard-summarization-results}
Table~\ref{tab:standard-gain-ci-rank} reports normalized $F_1$ gains and
approximate 95\% confidence intervals across five splits on \mydata{},
along with rank correlations on \mydata{}, TVSum, and SumMe. The
largest normalized gain is 0.794 for mpA\_uvS, which closes 79.4\% of
the gap between PoR and PoH. Five methods score below PoR. After
normalizing each correlation by its dataset's corresponding human
reference, \mydata{} has the lowest Spearman's $\rho$ and Kendall's
$\tau$ for 13 of the 17 methods (76.5\%) with correlations available
on all three datasets.

\begin{table}[t]
\centering
\caption{\textbf{Standard summarization results.} Normalized gains and approximate
95\% confidence intervals refer to $F_1$ on SumReason. Normalized gain is
$G=(F_1-PoR)/(PoH-PoR)$, with $F_1$ expressed as a percentage.
The dataset columns show raw Spearman's $\rho$ and Kendall's $\tau$.
The final row counts methods for which each dataset has the lowest value
on both metrics after dividing each correlation by its dataset's
corresponding PoH correlation. The count excludes PoR, PoH, and V2Xum-LLM.}
\label{tab:standard-gain-ci-rank}
\setlength{\tabcolsep}{3pt}
\renewcommand{\arraystretch}{1.1}
\resizebox{\linewidth}{!}{%
\begin{tabular}{@{}l|ccccc@{}}
\midrule

\textbf{Method} &
\shortstack{\textbf{Normalized gain}\\$G$ ($F_1$)} &
\shortstack{\textbf{Approx.\ 95\% CI}\\for $F_1$ (\%)} &
\shortstack{\textbf{SumReason}\\$\rho/\tau$} &
\shortstack{\textbf{TVSum}\\$\rho/\tau$} &
\shortstack{\textbf{SumMe}\\$\rho/\tau$} \\
\midrule

PoR         & $0.000$  & $[48.78,\,60.50]$ & $\approx 0\,/\,\approx 0$         & $\approx 0\,/\,\approx 0$ & $\approx 0\,/\,\approx 0$ \\
PoH         & $1.000$  & $[56.49,\,65.91]$ & $0.394\,/\,0.348$                 & $0.204\,/\,0.177$         & $0.213\,/\,0.205$ \\
\midrule

DR-DSN      & $-3.161$ & $[28.61,\,35.95]$ & $0.024\,/\,0.018$                 & $0.026\,/\,0.020$         & $0.048\,/\,0.047$ \\
VASNet      & $-0.324$ & $[45.53,\,58.9]$ & $0.035\,/\,0.027$                 & $0.170\,/\,0.160$         & $0.170\,/\,0.160$ \\
SUM-FCN     & $0.273$  & $[48.53,\,64.29]$ & $0.035\,/\,0.026$                 & $0.016\,/\,0.012$         & $0.186\,/\,0.167$ \\
DSNet       & $0.669$  & $[52.24,\,66.14]$ & $0.088\,/\,0.065$                 & $0.083\,/\,0.064$         & $0.181\,/\,0.162$ \\
PGL-SUM     & $-0.014$ & $[45.49,\,63.28]$ & $0.030\,/\,0.025$                 & $0.206\,/\,0.157$         & $0.116\,/\,0.104$ \\
STVT        & $0.731$  & $[52.38,\,66.89]$ & $ 0.130\,/\, 0.120$ & $0.131\,/\,0.100$         & $0.172\,/\,0.154$ \\
CSTA        & $0.000$  & $[45.57,\,63.45]$ & $0.152\,/\,0.169$                 & $0.255\,/\,0.194$         & $0.274\,/\,0.246$ \\
SUM-GAN-AAE & $-0.105$ & $[49.70,\,57.83]$ & $\approx 0\,/\,\approx 0$         & $-0.062\,/\,-0.047$       & $0.230\,/\,0.207$ \\
AC-SUM-GAN  & $0.206$  & $[51.80,\,60.10]$ & $0.040\,/\,0.030$                 & $0.041\,/\,0.031$         & $0.088\,/\,0.102$ \\
CA-SUM      & $0.384$  & $[50.57,\,63.92]$ & $0.030\,/\,0.020$                 & $0.210\,/\,0.160$         & $0.084\,/\,0.063$ \\
Uformer     & $0.701$  & $[54.62,\,64.25]$ & $\approx 0\,/\,\approx 0$         & $0.164\,/\,0.126$         & $0.139\,/\,0.124$ \\
RS-SUM      & $0.149$  & $[47.55,\,63.54]$ & $0.070\,/\,0.060$                 & $0.106\,/\,0.080$         & $0.015\,/\,0.007$ \\
SegSum      & $0.572$  & $[55.84,\,61.2]$ & $0.050\,/\,0.030$                 & $0.057\,/\,0.044$         & $0.154\,/\,0.138$ \\
mpA\_uvS    & $0.794$  & $[55.09,\,65.07]$ & $0.040\,/\,0.030$                 & $0.070\,/\,0.053$         & $0.200\,/\,0.179$ \\
SummDiff    & $0.220$  & $[45.81,\,66.29]$ & $0.208\,/\,0.162$                 & $0.255\,/\,0.195$         & $0.285\,/\,0.256$ \\
V2Xum-LLM   & $-2.057$ & $[26.50,\,53.59]$ & ---                               & ---                       & --- \\
LLMVS       & $0.159$  & $[43.71,\,67.52]$ & $0.082\,/\,0.075$                 & $0.275\,/\,0.211$         & $0.282\,/\,0.253$ \\
P2S         & $0.512$  & $[54.08,\,62.13]$ & $0.121\,/\,0.113$                 & $0.100\,/\,0.076$         & $0.060\,/\,0.050$ \\
\midrule
\shortstack[l]{\textbf{Lowest normalized}\\$\rho$ and $\tau$}
& --- & --- & \textbf{13/17 (76.5\%)} & 2/17 (11.8\%) & 2/17 (11.8\%) \\
\midrule

\end{tabular}%
}
\end{table}

\clearpage

\section{Zero-Shot MLLM Evaluation Setup}
\label{sec:mllm_details}

We evaluate multimodal large language models (MLLMs) without
task-specific fine-tuning. The pipeline scores query relevance
using either local scene context or full-video context and uses
those scores to construct a summary.

\textbf{Pipeline Architecture.}
Given a video $V$ and a query $Q$, we use fixed 2-second segments
or KTS-derived semantic shots as scoring units in both input settings.

\textbf{Local scene context.}
We score each segment independently. For each segment, we sample
frames at 1~fps, up to 16 frames, and send them to the MLLM together
with $Q$ in a single API call. The model returns an integer relevance
score from 1 to 5 for that segment.

\textbf{Full-video context.}
We provide the full video $V$ together with $Q$. The model assigns
a relevance score from 1 to 5 to each scoring unit using context
from the entire video.

In both settings, we map the segment scores to frame-level
importance scores and construct summaries using 0/1 knapsack
optimization under a 15\% duration budget. We compute $F_1$
against the human reference summaries.

\subsection{Scene-level Prompt Template}
The following system prompt is used for independent scene-level scoring.

\begin{quote}
\small
\ttfamily
You are an expert video summarization judge specializing in visual temporal reasoning and query-conditioned relevance evaluation.
\textbf{Task:} You are given a natural-language query and a temporal sequence of sampled frames from a single video scene. Judge how relevant this scene is to the query and assign an integer relevance score from 1 to 5.\\
\textbf{Relevance Rubric:}
\begin{itemize}[leftmargin=*,noitemsep,topsep=0pt]
    \item 1 (Irrelevant): No visual elements related to the query; background filler.
    \item 2 (Marginally Relevant): Minor related visual context, misses the core event.
    \item 3 (Moderately Relevant): Partially depicts the queried event, lacking key details/actions.
    \item 4 (Highly Relevant): Clearly depicts the queried event with strong visual evidence.
    \item 5 (Essential): A primary visual highlight directly satisfying the central query intent.
\end{itemize}
\textbf{Instructions:}
1. Analyze the visual content and temporal progression across the frames.
2. Compare the visual evidence against the query.
3. Answer with a single integer from 1 to 5, nothing else.
\textbf{Query:} "<QUERY>"
{[sampled scene frames]}
\end{quote}

\subsection{Full-Video Prompt Template}
The following system prompt is used for segment scoring with full-video context.
\begin{quote}
\small
\ttfamily
You are an expert video summarization judge specializing in visual temporal reasoning and query-conditioned relevance evaluation.
\textbf{Task:} You are given a full video and a natural-language query. The video is divided into <N> scenes by the timestamps below. For EACH scene, judge how relevant it is to the query and assign an integer relevance score from 1 to 5.\\
\textbf{Relevance Rubric:}
\begin{itemize}[leftmargin=*,noitemsep,topsep=0pt]
    \item 1 (Irrelevant): No visual elements related to the query; background filler.
    \item 2 (Marginally Relevant): Minor related visual context, misses the core event.
    \item 3 (Moderately Relevant): Partially depicts the queried event, lacking key details/actions.
    \item 4 (Highly Relevant): Clearly depicts the queried event with strong visual evidence.
    \item 5 (Essential): A primary visual highlight directly satisfying the central query intent.
\end{itemize}

\textbf{Scenes (start--end, in seconds):}\\
Scene 1: <start>--<end>s\\
Scene 2: <start>--<end>s\\
\ldots\\
\textbf{Instructions:}
1. Watch the whole video.
2. For each scene, compare its visual content to the query.
3. Output exactly one line per scene listed above, in the format "<scene number>: <score>" (for example "7: 4"), in order, covering all <N> scenes, and nothing else.\\
\textbf{Query:} "<QUERY>"
{[full video]}
\end{quote}

\section{Future Work}\label{sec:app_limitations}

\textbf{Broader impact.} This work enables testing AI systems to summarize videos by making them better understand user intent and complex reasoning, enabling more efficient and personalized access to large-scale video content.

Finally, while \mydata{} enables for consistent evaluation using multiple human annotations, summary quality is inherently multi-faceted and cannot be fully captured by overlap-based metrics alone. Measures such as F1 provide a useful and standard benchmark, but future work may further enrich evaluation by considering user intent, diversity, and human preference.

\section{Video Annotation Framework}

\begin{figure}[h]
    \centering
    \includegraphics[width=1.0\linewidth]{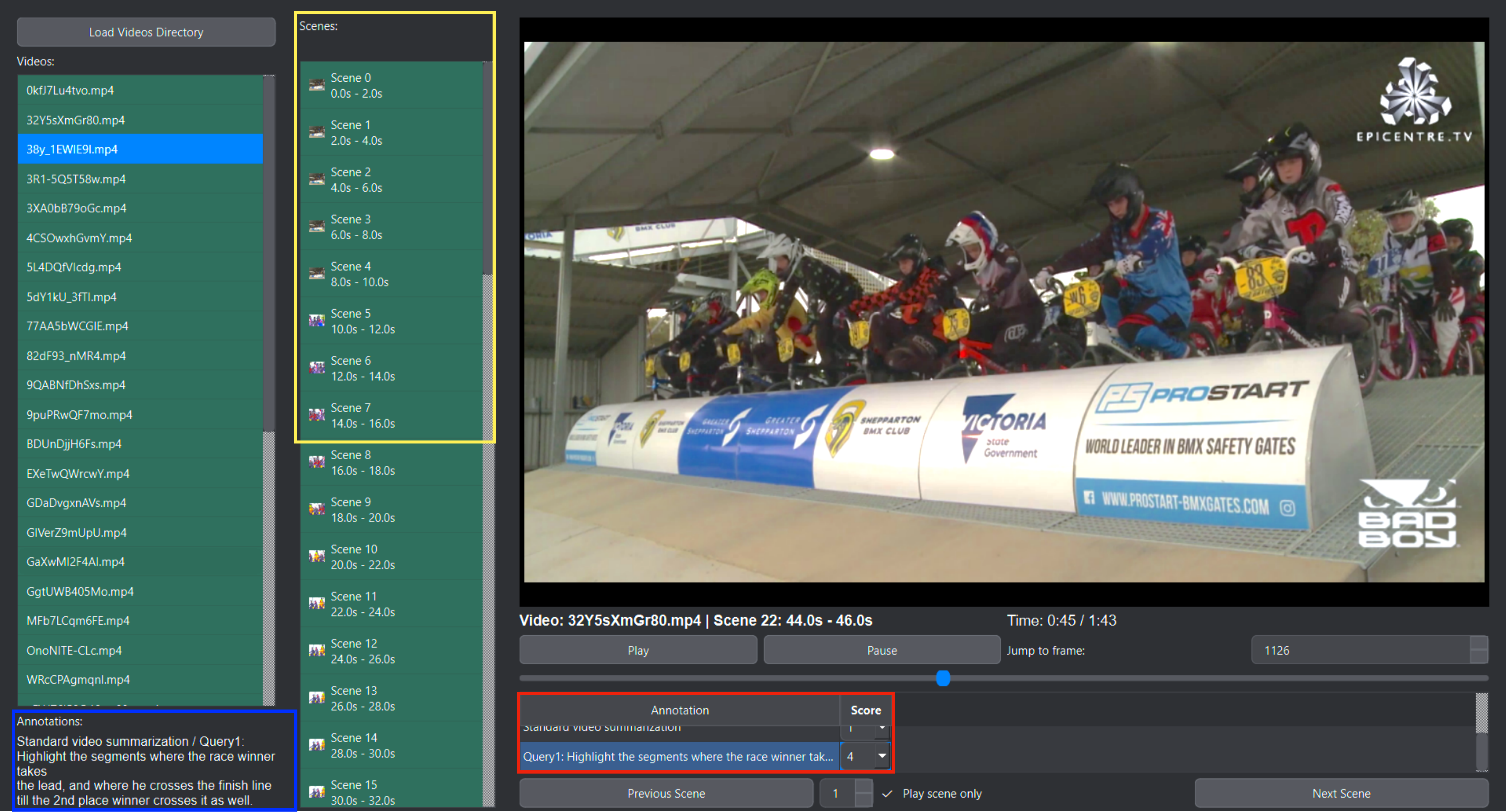}
    \caption{\textbf{Video annotation framework.} The framework presents the video player (top-right), a timeline for precise temporal navigation, and an annotation panel (bottom) where annotators assign importance scores to selected segments based on a given query. The left panel lists available videos and pre-segmented scenes, enabling efficient navigation and consistent annotation across the dataset. 
    This design supports fine-grained, query-conditioned annotation and facilitates multi-annotator consistency.
    }
    \label{fig:annotation_app}
\end{figure}

\textbf{Video annotation framework overview.} To support consistent and efficient data collection, we developed a dedicated video annotation interface tailored for video summarization. As shown in Figure~\ref{fig:annotation_app}, the framework allows annotators to view videos alongside a structured set of pre-segmented scenes, enabling precise temporal navigation and selection. Annotators are provided with a query and are asked to assign importance scores to specific segments using an intuitive annotation panel or they are asked to add an importance score for each shot based on the general importance of a shot within the video (standard setting). The system includes a timeline slider for fine-grained control, real-time playback, and visual indicators of segment boundaries, ensuring accurate alignment between video content and annotations. A side panel lists all available scenes within each video, allowing annotators to systematically review and compare segments. This design promotes consistency across annotators and supports efficient collection of high-quality and reasoning-driven annotations.
\end{document}